\documentclass{siamart251216}

\usepackage{amsfonts}
\usepackage{bbm}
\usepackage{microtype}
\usepackage{needspace}
\usepackage{enumitem}
\usepackage{mathtools}
\usepackage{comment}

\allowdisplaybreaks

\hypersetup{
  pdftitle={Minimax convergence rates for synchronous RVI Q-learning in weakly communicating MDPs},
  pdfkeywords={Non-expansive stochastic approximation, finite-time bounds, relative value iteration Q-learning},
  pdfauthor={Avik Kar, Siddharth Chandak, Rahul Singh, Shalabh Bhatnagar}
}

\newsiamthm{assumption}{Assumption}
\newsiamremark{example}{Example}
\newsiamremark{remark}{Remark}

\newcommand{\eps}{\epsilon}

\newcommand{\ust}{^\star}

\newcommand{\bE}{\mathbb{E}}

\newcommand{\bP}{\mathbb{P}}

\newcommand{\bR}{\mathbb{R}}
\newcommand{\bZ}{\mathbb{Z}}
\newcommand{\bo}{\mathbf{1}}

\newcommand{\cA}{\mathcal{A}}

\newcommand{\cF}{\mathcal{F}}
\newcommand{\cG}{\mathcal{G}}

\newcommand{\cS}{\mathcal{S}}

\newcommand{\cX}{\mathcal{X}}

\newcommand{\ol}[1]{\overline{#1}}
\newcommand{\flbr}[1]{\left\{#1\right\}}
\newcommand{\sqbr}[1]{\left[#1\right]}
\newcommand{\br}[1]{\left(#1\right)}

\newcommand{\norm}[1]{\left\Vert #1 \right\Vert}

\newcommand{\ceil}[1]{\left\lceil #1 \right\rceil}
\newcommand{\floor}[1]{\left\lfloor #1 \right\rfloor}

\newcommand{\ind}[1]{\text{\usefont{U}{bbm}{m}{n}1}\br{#1}}
\newcommand{\uc}[1]{^{\br{#1}}}

\newcommand{\fix}{\operatorname{Fix}}

\headers{Minimax rate for RVI Q-learning}{A. Kar, S. Chandak, R. Singh, and S. Bhatnagar}
\title{Minimax Convergence Rates for Synchronous RVI Q-learning in Weakly Communicating MDPs}

\author{Avik Kar\thanks{Department of Computer Science and Automation, Indian Institute of Science, Bengaluru, India (\email{avikkar@iisc.ac.in}, \email{shalabh@iisc.ac.in}).}
\and Siddharth Chandak\thanks{Department of Electrical Engineering, Stanford University, Stanford, California, USA \mbox{(\email{chandaks@stanford.edu}).}}
\and Rahul Singh\thanks{EPITA, Laboratoire Recherche de l'EPITA, Paris, France (\email{rahulsingh0188@gmail.com}).}
\and Shalabh Bhatnagar\footnotemark[1]}

\begin{document}

\maketitle

\begin{abstract}
    We study the finite-time performance of synchronous relative value iteration (RVI) $Q$-learning on finite average-reward Markov decision processes (MDPs). The previous best bound on the expected suboptimality of the greedy policy with respect to the last $Q$-iterate was $O(n^{-1/10+\epsilon})$, $\epsilon>0$, for unichain MDPs. We improve on this result in three ways. First, with stepsizes $\alpha_n=(n+K_0)^{-2/3}$, we sharpen the rate to $O(\sqrt{\log(|\cS||\cA|)}\,(1+\log (n))\,n^{-1/6})$, where $|\cS|$ and $|\cA|$ are the numbers of states and actions. Second, our bounds hold for the broader class of weakly communicating MDPs. Third, we also establish an $\widetilde O(n^{-1/6})$ bound that holds with high probability uniformly over all $n$. We also construct horizon-dependent instances on which, under the same stepsizes, the greedy policy has suboptimality $\Omega(n^{-1/6})$, so this rate cannot be improved for this stepsize. Our upper bounds follow from a general analysis of stochastic Krasnosel'skii--Mann iterations with non-expansive operators and residual-dependent martingale noise, for which we establish root mean-squared and high-probability residual bounds. We apply these results to RVI $Q$-learning by controlling its sampling noise almost surely with respect to the fixed-point residual and a hitting-time parameter of the MDP.
\end{abstract}



\section{Introduction}
\label{sec:intro}

Average-reward reinforcement learning (RL), in which the learning agent aims to maximize the long-run average reward, provides a natural model for sequential decision-making problems in systems where steady-state performance is crucial, and there is no prescribed terminal time, such as queueing networks, inventory control, robotics, power-grid management, and communication networks~\cite{puterman2014markov}. In contrast, discounted RL assigns geometrically decaying weights to future rewards and therefore does not directly capture the long-run steady-state performance of a policy. From an analytical perspective, however, discounting provides a crucial simplification: the corresponding Bellman operator is a contraction, and the value function is its unique fixed point~\cite[Chapter 6]{puterman2014markov}. Similar properties hold in undiscounted problems when the state process reaches a terminal state almost surely under every policy~\cite{bertsekas1991analysis}. This contractive structure underlies much of the finite-time theory for value-based RL algorithms such as \(Q\)-learning and TD-learning~\cite{evendar2003learning,wainwright2019stochastic,chen2020finite,srikant2019finite,li2024minimax}. Average-reward RL is inherently more challenging from this perspective: in the absence of discounting, the Bellman operator and related maps, such as the Relative Value Iteration (RVI) map, are generally only non-expansive. Moreover, solutions of the average-reward optimality equation, i.e., optimal \(Q\)-functions, are never unique. For unichain MDPs, the solution set has one degree of freedom~\cite[Chapter 8]{puterman2014markov}, whereas for the weakly communicating MDPs studied here, the solution set is, in general, higher dimensional~\cite{schweitzer1978functional,wan2024convergence}.

RVI $Q$-learning, introduced in~\cite{abounadi2001learning}, is one of the earliest provably convergent model-free value-based algorithms for average-reward RL. Its update~\eqref{eq:sync_rvi_q_learning_sa} combines a sampled Bellman step with an iterate-dependent normalization term that removes the undetermined additive component of the $Q$-function and stabilizes the iterates. Under certain regularity conditions on the normalization functional $f$ and standard choices of the stepsize sequence, \cite{abounadi2001learning} established almost-sure convergence of both synchronous and asynchronous RVI $Q$-iterates for unichain MDPs. Their result is asymptotic and does not quantify the number of iterations required for the greedy policy to become nearly optimal. The goal of the current work is to provide such a finite-time performance guarantee for synchronous RVI $Q$-learning by studying the fixed-point residual, which upper bounds the suboptimality of the greedy policy induced by the current $Q$-iterate. The upper bound that this work derives is \emph{minimax} in the sense that it gives the worst-case convergence bound for a class of weakly communicating MDPs
with common bounds on the cardinalities of the state and action spaces, the hitting-time parameter
$D$ in~\eqref{def:D}.

Due to the non-expansive nature of the relevant operators, the finite-time analysis available for contractive settings cannot be applied here. Moreover, although the average-reward Bellman operator is non-expansive under the sup-norm, the RVI map is non-expansive only under the span seminorm. A standard approach is to analyze an auxiliary iteration in which the constant optimal average reward replaces the iterate-dependent normalization term. The auxiliary map is non-expansive under the sup-norm, and the corresponding iterates, when run with the same samples, admit the same residuals as the RVI iterates. Hence, obtaining finite-time guarantees for RVI $Q$-learning reduces to analyzing stochastic Krasnosel'skii--Mann (KM) iterations with non-expansive operators under an arbitrary norm.

\cite{bravo2024stochastic} develops a finite-time analysis for the following stochastic KM iteration:
\begin{align*}
x_{n+1} = x_n + \alpha_{n+1} (T x_n - x_n + M_{n+1}), ~n \geq 0,
\end{align*}
where $T$ is a non-expansive operator, $\{\alpha_n\}$ is a stepsize sequence, and $\{M_n\}$ is a conditionally centered noise sequence with uniformly bounded second moment. They show that the expected residual $\bE\norm{x_n - T x_n}$ decays at a rate of $\widetilde{O}(n^{-\frac{1}{6}})$\footnote{$\widetilde{O}$ suppresses poly-logarithmic dependence in $n$.}. However, for synchronous RVI $Q$-learning, the second moment of the sampling noise is not uniformly bounded and instead grows with the current iterate. To handle this iterate-dependent noise, \cite{bravo2024stochastic} first derive a time-varying upper bound on the RVI iterates and then substitute this bound into their finite-time residual estimate. This yields a weaker rate of $O(n^{-\frac{1}{10}+\eps})$ for $\eps \in (0,\frac{1}{10})$, which was the previous best finite-time guarantee for the residuals of the RVI iterates.

The current work establishes that, for weakly communicating MDPs, the second moment of the sampling noise can be controlled directly by the fixed-point residual, rather than by the magnitude of the iterates. This allows us to avoid first deriving a separate time-varying bound on the iterates and then substituting that bound into the residual analysis. Instead, we control the residual and the accumulated noise simultaneously.

The key difficulty is that these two quantities depend on each other. A sample-path bound on the residual at time $n$ involves a weighted average of the noise terms encountered so far, while the second moment of this accumulated noise is controlled by the past residuals. We resolve this circular dependence with a running-maximum argument. The root mean-squared residual at time $n$ is bounded by a vanishing factor times the largest earlier root mean-squared residual, plus a decaying term. Hence, the running maximum stays bounded, and substituting this bound back yields the $\widetilde{O}(n^{-\frac{1}{6}})$ root mean-squared residual bound when polynomial stepsize with exponent $2/3$ is used. An $\Omega(n^{-1/6})$ lower bound at this exponent is established for any fixed stepsize offset and zero initialization. The construction uses a deterministic diameter-one MDP chosen for each horizon, with order of $n^{1/6}$ states and actions.

We apply an inductive argument on a sequence of good events in order to obtain a high-probability bound. On the event that the residual bounds have held up to the current time, martingale concentration controls the accumulated noise with high probability, which in turn implies the desired residual bound at the next time step. A union bound then gives a residual guarantee that holds simultaneously for all iterations with probability at least $1-\delta$.

\subsection{Summary of Results}
\label{subsec:summary}
We consider the polynomial stepsize sequence $\{\alpha_n\}$ of the form $\alpha_n=(n+K_0)^{-a}$, $a\in (1/2,1)$, $K_0\geq 1$. For convenience, define the rate function
\begin{align}\label{def:beta}
    \beta_{n}(a) \coloneqq 
    \begin{cases}
        \br{\frac{K_0}{n+K_0}}^{a-\frac12}, & \frac{1}{2} < a < \frac{2}{3},\\[1mm]
        \frac{K_0^{1/6} (1 + \log(n))}{(n+K_0)^{1/6}}, & a = \frac{2}{3},\\[1mm]
        \br{\frac{K_0}{n+K_0}}^{\frac{1-a}{2}}, & \frac{2}{3} < a < 1.
    \end{cases}
\end{align}
We first summarize our results for synchronous RVI $Q$-learning on weakly communicating MDPs with the hitting-time parameter $D$ defined in \eqref{def:D}, finite state and action spaces, $\cS$ and $\cA$, respectively.
\begin{enumerate}[leftmargin=*]
    \item Let $\Delta_n$ denote the suboptimality of the greedy policy with respect to the $Q$-iterate at the $n$-th iteration. Theorem~\ref{thm:rvi_q_learning_convergence} bounds $\Delta_n$ in expectation and with high probability. If $K_0^{a-\frac{1}{2}} = \Omega\br{D\sqrt{\log(|\cS||\cA|)}}$, then for all $n \geq 1$,
    \begin{align*}
        \bE[\Delta_n] &\leq O\br{D \sqrt{\log(|\cS||\cA|)} \beta_n(a)}.
    \end{align*}
    Further, if  $K_0 = \Omega\br{\br{D^2\log\br{|\cS||\cA|D/\delta}}^{\frac{1}{2a-1}}}$, then with probability at least $1-\delta$,
    \begin{align*}
        \Delta_n &\leq O\br{D\sqrt{1+\log\br{\tfrac{|\cS||\cA|n}{\delta}}}\beta_n(a)},~\forall n\geq 1.
    \end{align*}
    The best exponent of $-1/6$ is achieved at $a=2/3$ in both cases.
    \item For stepsize sequence $\{\alpha_k\}$, Theorem~\ref{thm:rvi_policy_lower} gives a lower bound on $\Delta_n$ of order $(1+\tau_n)^{-1/2}$ on a horizon-dependent instance, where $\tau_n=\sum_{k=1}^n\alpha_k(1-\alpha_k)$. The lower bound holds for every normalization functional and greedy tie rule. For polynomial stepsizes, this yields $\Delta_n=\Omega(n^{-(1-a)/2})$, so the upper bounds in item 1 are tight in $n$ up to logarithmic factors for every $a\in[2/3,1)$. In particular, the $n^{-1/6}$ rate at $a=2/3$ cannot be improved for this stepsize.

\end{enumerate}
\noindent We also bound the residuals of stochastic KM iterations with non-expansive operators.

\begin{enumerate}[leftmargin=*]
    \item For stepsizes $\alpha_n=(n+K_0)^{-a}$, Theorem~\ref{thm:nonexp_sa_residual_rate} gives a root mean-squared residual of order $\beta_n(a)$ for every $a\in(1/2,1)$ and $K_0\geq1$ when the noise variance grows with the current residual (Assumption~\ref{assum:mart}). There exist positive constants $\mathfrak{c}, C > 0$, depending only on $a$, such that if $K_0^{a-1/2}\geq \mathfrak{c} \sigma\sqrt{C_d}$, then the prefactor is bounded as $C(1+\norm{x_0-x\ust})(1+\sigma\sqrt{C_d})$, where $x\ust$ is any fixed point of $T$, $\sigma$ is the growth constant of the noise, and $C_d$ is a constant that depends on the underlying metric space.

    \item Under the almost-sure noise growth condition in Assumption~\ref{assum:mart_as}, there exist positive constants $\mathfrak{c}, C > 0$, depending only on $a$, such that if
    $K_0^{a-1/2}\geq \mathfrak{c} \sigma\Lambda_\infty \sqrt{\log\br{\tfrac{\pi^2 dK_0^2}{3\delta}}}$,
    Theorem~\ref{thm:hp_residual_as} gives the following bound with probability at least $1-\delta$, simultaneously for all $n\geq1$,
    \begin{align*}
        \norm{Tx_n-x_n} \leq C\norm{x_0-x\ust}\br{\frac{K_0}{n+K_0}}^{(1-a)/2} + C \sigma \Lambda_\infty \beta_n(a) \sqrt{\log\br{\frac{\pi^2 dn^2}{3\delta}}}.
    \end{align*}
    Here, $d$ is the dimension of the iterates and $\Lambda_\infty$ depends on the underlying metric space.
\end{enumerate}

\subsection{Related Work}
\label{subsec:related}

\paragraph{Average-reward $Q$-learning}
\cite{abounadi2001learning} proposes the RVI $Q$-learning algorithm for average-reward MDPs and proves that the iterates converge to an optimal $Q$-function if the MDP is unichain.~\cite{wan2024convergence} establishes convergence for weakly communicating MDPs. \cite{wan2021learning} proposes the differential $Q$-learning algorithm, which does not use a normalization functional, and proves its asymptotic convergence. More recent work has developed finite-time guarantees for average-reward $Q$-learning under additional structure. \cite{chen2026seminorm} develops finite-time guarantees under seminorm contraction and applies them to $J$-step synchronous $Q$-learning. Their analysis relies on span contraction of the associated multi-step operator and yields an $O(n^{-1/2})$ root mean-squared span error with suitably chosen diminishing stepsizes. In the asynchronous setting,~\cite{chen2025adaptive} obtains last-iterate guarantees using adaptive, state-action-dependent stepsizes under a one-step span-contraction assumption. \cite{chen2026contraction} constructs an instance-dependent seminorm after a lazy transformation of the dynamics and obtains an $\widetilde{O}(\epsilon^{-2})$ sample complexity under a reachability condition. These results demonstrate the power of contraction. However, the average reward model does not admit a contractive structure in general.

To accommodate a broader setup, the analysis needs to be based on the theory of stochastic fixed-point iterations generated by maps that are non-expansive with respect to an arbitrary norm. \cite{bravo2024stochastic} develops techniques to analyze stochastic KM iteration under uniformly bounded noise variance and obtain an expected residual rate of order $\widetilde{O}(n^{-\frac{1}{6}})$. Applied directly to RVI $Q$-learning, however, the available analysis controls the noise via the magnitude of the iterates and yields a slower rate of $O(n^{-1/10+\eps})$, $\eps>0$. 
\cite{lee2025near}, a complementary work, introduces a Halpern iteration-based $Q$-learning algorithm and obtains that one needs $O(\eps^{-2})$ samples to obtain an $\eps$-optimal policy.

\paragraph{Analysis of non-expansive KM iterations}
Our analysis builds on the theory of KM iteration in arbitrary normed spaces. For deterministic iterations generated by a non-expansive map, sharp fixed-point residual bounds were developed by~\cite{cominetti2014rate} and~\cite{bravo2018sharp}.~\cite{bravo2019rates} extended this framework to inexact evaluations of the map. For stochastic perturbations,~\cite{bravo2024stochastic} introduced a noise-averaging transformation that converts the stochastic recursion into an inexact KM iteration. Under uniformly bounded noise variance, this approach gives an expected residual rate of order $\widetilde{O}(n^{-\frac{1}{6}})$. We extend the result to the case in which the noise variance scales with the current residual.

\paragraph{High-probability rates}
\cite{bravo2024stochastic} study the stochastic KM recursion~\eqref{def:iter} and use Markov's inequality to bound the residual at a fixed iteration with a factor $1/\delta$. For this recursion in an arbitrary finite-dimensional norm, the current work bounds the residual at every iteration on a single event of probability at least $1-\delta$. The almost-sure noise bound in Assumption~\ref{assum:mart_as} allows the perturbation to grow with the current residual and to persist at a fixed point. High-probability bounds have been analyzed for other non-expansive iterations in normed spaces. For example,~\cite{pischke2026asymptotic} shrink the current iterate toward an anchor before the KM update. Under their boundedness conditions and an $O(n^{-2})$ bound on the expected norm of the approximation error, they control the probability of a residual exceeding a given tolerance at any iteration from a specified index onward.~\cite{diakonikolas2026solving} uses anchored Halpern updates with a variance-reduced estimator built from batches of clipped oracle differences. With a bounded-variance oracle, the guarantee controls the residual at the epoch outputs on a common high-probability event.

\subsection{Organization of the Paper}

Section~\ref{sec:rvi_intro} introduces the average-reward MDP and the synchronous RVI $Q$-learning update, then states upper and lower bounds on the suboptimality of the policy greedy with respect to the $Q$-iterate. Section~\ref{sec:nonexp_sa} develops sample-path, mean-square, and high-probability residual bounds for stochastic KM iterations. Section~\ref{sec:main_proof} relates the RVI iterates to the centered Bellman operator, verifies the sampling-noise conditions, and applies the residual bounds to policy suboptimality. Section~\ref{sec:conclusion} discusses the rates and open questions. Appendix~\ref{sec:pro_amdp} gives supporting MDP results and the lower-bound construction. Appendices~\ref{sec:aux} and~\ref{sec:mds} contain the stepsize estimates and martingale inequalities, respectively.

\section{Synchronous RVI Q-Learning and the Main Results}
\label{sec:rvi_intro}
\paragraph{Notation} $\bo$ denotes the all-ones vector in $\bR^{\cS\times \cA}$, and
\begin{align*}
    \norm{x}_{\rm sp}\coloneqq \max_{1\leq i \leq d}x(i)-\min_{1\leq i \leq d}x(i)
\end{align*}
denotes the span seminorm of the vector $x \in \bR^{d}$, $d \in \{1,2,\ldots\}$. For a set $\cX$, $\Delta_\cX$ denotes the probability simplex on $\cX$, and $|\cX|$ denotes its cardinality. For any $x, y \in \bR$, $\ceil{x}$ denotes the smallest integer such that $\ceil{x}\geq x$, and $x\vee y= \max\{x,y\}$.

\subsection{Average-Reward MDPs}
Let $(\cS,\cA,p,r)$ be a Markov Decision Process (MDP), where $\cS$ and $\cA$ are finite state and action spaces, respectively, with $|\cS|, |\cA| \geq 2$, $p(s,a,\cdot) \in \Delta_\cS$ governs the state transitions and $r: \cS \times \cA \times \cS \to [0,1]$ is the reward function.~For simplicity, we consider $r$ to be $[0,1]$-valued.~For a stationary policy $\pi: \cS \to \Delta_\cA$, its average reward is
\begin{align*}
    J(\pi,s)\coloneqq \liminf_{t\to\infty}\frac{1}{t}\bE_\pi\sqbr{\sum_{\tau=0}^{t-1}r(S_\tau,A_\tau,S_{\tau+1}) \mid S_0 = s}.
\end{align*}
Here, $\bE_\pi$ denotes the expectation under the application of policy $\pi$. We assume that the MDP satisfies the following assumption.
\begin{assumption}[Weakly communicating]\label{assum:wc}
    The MDP $(\cS, \cA, p, r)$ is weakly communicating, i.e., the state space admits a partition $\cS = \cS_{\rm c} \cup \cS_{\rm t}$, where $\cS_{\rm c}$ is closed, i.e., $\sum_{s'\in\cS_{\rm c}}{p(s,a,s')} = 1$ for every $s \in \cS_{\rm c}$ and $a \in \cA$, every state of $\cS_{\rm c}$ is accessible from every other state of $\cS_{\rm c}$ under some stationary deterministic policy, and every state of the possibly empty set $\cS_{\rm t}$ is transient under every stationary policy.
\end{assumption}
The class of weakly communicating MDPs contains both the unichain and the communicating MDPs; see~\cite[Section 8.3]{puterman2014markov}. Under the above assumption, the gain of a policy may depend on the initial state, and we write $J(\pi) \coloneqq \min_{s\in\cS}{J(\pi,s)}$. The optimal average reward $J\ust \coloneqq \sup_\pi{J(\pi,s)}$ does not change with $s$, and hence, $J\ust = \sup_\pi{J(\pi)}$.~The average-reward optimality equation~(AROE) is
\begin{align}
    J + Q(s,a) = \sum_{s' \in \cS}{p(s,a,s') \br{r(s,a,s') + V_Q(s')}}, \label{eq:rvi_aroe}
\end{align}
$\forall (s,a)$, where $V_Q(s) \coloneqq \max_{a\in \cA}{Q(s, a)}$. Assumption~\ref{assum:wc} is known to be sufficient for the existence of a solution to the AROE~\eqref{eq:rvi_aroe} with $(J\ust, Q\ust) \in \bR \times \bR^{\cS \times \cA}$. In that case, $(J\ust, Q\ust + c \bo)$ too satisfies the AROE for every $c \in \bR$. These shifts need not exhaust the solution set. The AROE of a weakly communicating MDP may admit solutions that do not differ by a constant vector, and its solution set is, in general, a set with more than one degree of freedom~\cite{schweitzer1978functional,wan2024convergence}. A policy that chooses an action from $\arg\max_a Q\ust(s,a)$ when in state $s$ is optimal. See~\cite{puterman2014markov} for more details on average reward MDPs.

\subsection{Synchronous RVI Q-Learning}
\cite{abounadi2001learning} introduced the synchronous and asynchronous RVI $Q$-learning algorithms for learning a solution to the AROE. The synchronous RVI $Q$-learning updates the estimate of $Q\ust$ as follows: for all $(s,a) \in \cS \times \cA$,
\begin{align}
    Q_{n+1}(s,a) = Q_n(s,a) + \alpha_{n+1}\br{r(s,a,Y_{s,a}^{n+1})+V_{Q_n}(Y_{s,a}^{n+1}) - Q_n(s,a) - f(Q_n)}, \label{eq:sync_rvi_q_learning_sa}
\end{align}
where for each $n$, conditionally on $Q_0,Q_1,\ldots,Q_n$, the random variables $\{Y^{n+1}_{s,a}\}_{(s,a)}$, $n\geq 0$, are independent, with $Y^{n+1}_{s,a} \sim p(s,a,\cdot)$, and are independent of $Y^{m}_{s,a}$, $m\leq n$, $(s,a)\in\mathcal{S}\times\mathcal{A}$.
Here, $f:\bR^{\cS\times \cA}\to\bR$ is a normalization functional. $\{\alpha_n\}_{n\geq 1}$ denotes the stepsize sequence.~\cite{abounadi2001learning} showed that $(f(Q_n),Q_n)$, $n\geq 0$, converges to $(J\ust,Q\ust)$ with probability $1$ for unichain MDPs if the functional $f$ satisfies certain regularity conditions and if the stepsizes satisfy $\sum_{k\geq 1}{\alpha_k} = \infty$ and $\sum_{k\geq 1}{\alpha^2_k}< \infty$.

After $n$ updates, let $\pi_{Q_n}$ be a stationary deterministic greedy policy with respect to the current $Q$-iterate $Q_n$. Thus
\begin{align*}
    \pi_{Q_n}(s)\in\arg\max_{a\in\cA} Q_n(s,a), \qquad s\in\cS,
\end{align*}
with ties resolved arbitrarily. We bound the suboptimality $\Delta_n := J\ust-J(\pi_{Q_n})$.

\subsection{Upper Bounds on Policy Suboptimality}
\label{subsec:main_thm}

The bounds depend on a hitting-time parameter $D$ of the MDP. Let $\Pi_{\mathrm{SD}}$ denote the set of stationary deterministic policies. For $A \subseteq \cS$, let $\tau_A \coloneqq \inf\{t\geq 0: S_t \in A\}$ and $\tau_{s'} \coloneqq \tau_{\{s'\}}$. Define
\begin{align}
    D \coloneqq \max\flbr{\max_{s \neq s' \in \cS_{\rm c}}{\min_{\pi\in\Pi_{\mathrm{SD}}}{\bE_s^\pi[\tau_{s'}]}},~ \max_{\pi\in\Pi_{\mathrm{SD}}}{\max_{s\in\cS_{\rm t}}{\bE_s^\pi[\tau_{\cS_{\rm c}}]}}}. \label{def:D}
\end{align}
A maximum over an empty index set is $0$. Lemma~\ref{lem:bounded_hitting_time} shows that $D$ is finite. For stepsize offset $K_0\geq 1$, and $\delta\in(0,1)$, define
\begin{align}\label{def:Ln}
   L_n=\sqrt{\log\br{\tfrac{\pi^2 |\cS||\cA| (n\vee1)^2}{3\delta}}},\qquad
   \ell_0=\sqrt{\log\br{\tfrac{\pi^2 |\cS||\cA| K_0^2}{3\delta}}}.
\end{align}

\begin{theorem}[Convergence rate of synchronous RVI $Q$-learning] \label{thm:rvi_q_learning_convergence}
    Suppose Assumption~\ref{assum:wc} holds, and let $\{Q_n\}$ be generated by the synchronous update \eqref{eq:sync_rvi_q_learning_sa} with conditionally independent samples, an arbitrarily fixed $Q_0$, and a stepsize sequence given by
    \begin{align*}
        \alpha_n = (n+K_0)^{-a}, \qquad \frac{1}{2}<a<1, K_0 \geq 1,
    \end{align*}
    for every $n\geq1$. Let $\sigma=\sqrt{(1+2D)^2+16D^2}$ and let $\beta_n(a)$ be as in~\eqref{def:beta}. Then
    \begin{align*}
        \bE[\Delta_n] = O(\beta_n(a)), \quad \forall n \geq 1.
    \end{align*}
    Let $Q\ust$ be such that $(J\ust,Q\ust)$ solves the AROE~\eqref{eq:rvi_aroe}. There exist positive constants $\mathfrak{c}$ and $C$, depending only on $a$, such that the following two bounds hold. If $K_0^{2a-1} \geq \mathfrak{c}\sigma^2\log(2 |\cS||\cA|)$, then for all $n\geq 1$,
    \begin{align*}
        \bE[\Delta_n]
        &\leq C\br{1+\norm{Q_0-Q\ust}_\infty}
        \br{1+\sigma\sqrt{\log(2 |\cS||\cA|)}}\beta_n(a).
    \end{align*}
    If $K_0^{2a-1}\geq \mathfrak{c}\sigma^2\ell^2_0$, then with probability at least $1-\delta$, simultaneously for all $n\geq 1$,
    \begin{align*}
        \Delta_n
        &\leq C\norm{Q_0-Q\ust}_\infty\br{\frac{K_0}{n+K_0}}^{\frac{1-a}{2}}
        +C\sigma L_n\beta_n(a).
    \end{align*}
\end{theorem}

\begin{remark}\label{rem:f}
    The normalization functional $f:\bR^{\cS\times\cA}\to\bR$ may be any real-valued function. No additional regularity or growth conditions on $f$ are required. As the proof of Lemma~\ref{lem:equiv_iter} shows, for the same initial iterate and samples, changing $f$ shifts all entries of $Q_n$ by a common scalar. This preserves the set of greedy actions at each state. The asymptotic analyses of~\cite{abounadi2001learning} and~\cite{wan2024convergence} impose regularity conditions on $f$ to establish convergence of the iterates themselves. A poor choice of $f$ can cause the iterates to drift along $\bo$ and lead to numerical instability. For this reason, we recommend choosing $f$ that satisfies the conditions in~\cite{abounadi2001learning}.
\end{remark}
\begin{remark}[Explicit lower bound on $K_0$ for high-probability rate]\label{rem:K0_explicit}
    Let $\Gamma\coloneqq 2\mathfrak{c}\sigma^2/(2a-1)$. The condition $K_0^{2a-1}\geq \mathfrak{c}\sigma^2\ell^2_0$ of Theorem~\ref{thm:rvi_q_learning_convergence} holds whenever
    \begin{align*}
        K_0^{2a-1}\geq 2\mathfrak{c}\sigma^2\log\br{\frac{\pi^2 |\cS||\cA|}{3\delta}}+2\Gamma\log(\Gamma).
    \end{align*}
    Indeed, by~\eqref{def:Ln}, the condition says $K_0^{2a-1}\geq (2a-1)\Gamma \br{\frac{1}{2}\log\br{\frac{\pi^2 |\cS||\cA|}{3\delta}}+\log\br{K_0}}$, and $\log z\leq z/2$ for $z>0$ gives $\Gamma\log\br{K_0^{2a-1}}\leq\Gamma\log\Gamma+K_0^{2a-1}/2$. Since $\sigma\geq1$, it suffices that $K_0 = \Omega\br{\br{\sigma^2\log\br{|\cS||\cA|\sigma/\delta}}^{1/(2a-1)}}$.
\end{remark}

\subsection{Lower Bound on Policy Suboptimality}
In a deterministic MDP, each state-action pair has a unique next state and a fixed reward. Even in this setting, the greedy policy can be suboptimal after many iterations. We express the lower bound in terms of $\tau_n = \sum_{k=1}^n \alpha_k(1-\alpha_k)$.

\begin{theorem}[Lower bound for synchronous RVI $Q$-learning]\label{thm:rvi_policy_lower}
    Fix deterministic stepsizes $0<\alpha_k\leq 1$ and a horizon $n$ with $\sum_{k=1}^n\alpha_k\geq 100$. There exists a deterministic communicating MDP with rewards in $[0,1]$, $D=1$, and $|\cS|=|\cA| = 2\ceil{8\sqrt{1+\tau_n}} + 1$, admitting a solution $Q\ust$ of \eqref{eq:rvi_aroe} with $\norm{Q\ust}_\infty\leq 1$. For $Q_0=0$, every normalization functional $f$ and every policy greedy with respect to $Q_n$ in \eqref{eq:sync_rvi_q_learning_sa} satisfy
    \[
        J\ust-J(\pi_{Q_n}) \geq \frac{1}{288\sqrt{1+\tau_n}}.
    \]
\end{theorem}

The proof is in Appendix~\ref{subsec:rvi_policy_lower_proof}.

For $\alpha_k=(k+K_0)^{-a}$ with fixed $K_0\geq1$ and $0<a<1$, we have $\tau_n\sim n^{1-a}/(1-a)$. The suboptimality of the greedy policy with respect to the $Q$-iterates on the constructed MDP is of order $n^{-(1-a)/2}$; a matching upper bound on this instance is given at the end of Appendix~\ref{subsec:rvi_policy_lower_proof}. In particular, at $a=2/3$ the policy suboptimality on these instances is of order $n^{-1/6}$. Since $\beta_n(a)$ is of order $n^{-(1-a)/2}$ for $a\in(2/3,1)$ and $(1+\log n)n^{-1/6}$ for $a=2/3$, the upper bounds of Theorem~\ref{thm:rvi_q_learning_convergence} are tight in $n$ up to logarithmic factors for every $a\in[2/3,1)$. For $a<2/3$, however, the lower bound of Theorem~\ref{thm:rvi_policy_lower} decays faster than $n^{-1/6}$, and it remains open whether some stepsize schedule achieves a worst-case rate faster than $n^{-1/6}$, that is, whether $n^{-1/6}$ is optimal over all stepsize choices.

\begin{remark}[Choice of the state and action spaces]
    For each horizon $n$, we choose an MDP whose state and action spaces both have size of order $\sqrt{1+\tau_n}$. Choosing a hard instance for each horizon is standard in worst-case analysis. For example,~\cite[Theorem~3]{lee2025optimal} gives a Bellman-error lower bound for value iteration after $k$ iterations on a one-action unichain MDP with at least $k+2$ states. It remains open how slowly the expected suboptimality of the last greedy policy can decay on a single MDP as $n\to\infty$.
\end{remark}

\section{Non-Expansive Stochastic Approximation with Multiplicative Noise}\label{sec:nonexp_sa}
In this section, we derive the convergence rate of the residual of the stochastic KM iteration driven by a non-expansive map in both the mean-squared sense and with high probability, when the noise variance may grow with the residual error, and the stepsizes are polynomial.
\subsection{Setup}
Let $(\bR^d, \norm{\cdot})$ be a normed vector space and let $T:\bR^d \to \bR^d$ be a map that satisfies the following assumption.
\begin{assumption}\label{assum:map}
    $T:\bR^d \to \bR^d$ denotes a non-expansive map with respect to $\norm{\cdot}$; that is,
    \begin{align*}
        \norm{Tx - Ty} \leq \norm{x - y}, \qquad \forall x,y \in \bR^d.
    \end{align*}
    Let $\fix(T)$ denote the set of fixed-points of $T$, i.e., $\fix(T) \coloneqq \{x \in \bR^d \mid Tx = x\}$.~Then, $\fix(T)$ is non-empty.
\end{assumption}
We study the stochastic KM iteration, that is,
\begin{align}\label{def:iter}
    x_{n+1} = x_n + \alpha_{n+1} (T x_n - x_n + M_{n+1}), ~n \geq 0.
\end{align}
with $x_0$ fixed arbitrarily. Here, $\{\alpha_n\}$ is a deterministic stepsize sequence and $\{M_{n}\}$ is a possibly iterate-dependent martingale difference noise sequence adapted to the filtration $\{\cF_{n}\}_{n\geq0}$, where $\cF_n=\sigma(x_m,M_m,m\leq n)$ denotes the $\sigma$-algebra generated by the iterates and noise up to time $n$. The noise is allowed to grow with the current fixed-point residual, as formalized in Assumption~\ref{assum:mart} below.

\begin{assumption}[Martingale difference noise]\label{assum:mart}
    $\bE[M_{n+1}\mid\cF_n]=0$, $\forall n\geq 0$. Moreover, there exists a constant $\sigma>0$ such that, almost surely,
    \begin{align*}
        \bE\left[\norm{M_{n+1}}^2 \mid \cF_n\right] \leq \sigma^2 (1 + \norm{T x_n - x_n}^2).
    \end{align*}
\end{assumption}
For the high-probability bound, we need a growth condition stronger than the one in Assumption~\ref{assum:mart}, which is described in the next assumption.
\begin{assumption}[Martingale difference noise with almost sure growth]\label{assum:mart_as}
    For every $n\geq 0$, $\bE[M_{n+1}\mid\cF_n]=0$, and there exists a constant $\sigma>0$ such that, almost surely,
    \begin{align*}
        \norm{M_{n+1}}^2 \leq \sigma^2 (1 + \norm{T x_n - x_n}^2).
    \end{align*}
\end{assumption}

Assumption~\ref{assum:mart_as} is analogous to assuming almost surely $\norm{M_{n+1}} \leq \sigma (1 + \norm{T x_n - x_n})$. We consider polynomial stepsize sequences, formalized in the next assumption.
\begin{assumption}[Stepsizes]\label{assum:stepsize}
    The stepsizes are given by $\alpha_n = (n+K_0)^{-a}$, $\frac{1}{2}<a<1, K_0 \geq 1$ for every $n\geq1$.
\end{assumption}

\paragraph{Notation} For a set $A$, $A^c$ denotes its complement.~Empty sums are treated as $0$ and empty products as $1$.~The following quantities, all determined by the stepsize sequence of Assumption~\ref{assum:stepsize}, are used throughout this section and Appendix~\ref{sec:aux}:
\begin{align*}
    \tau_n \coloneqq \sum_{k=1}^{n}{\alpha_k(1-\alpha_k)}, \quad
    &\rho\uc{n}_0 \coloneqq \prod_{i=1}^{n}{(1-\alpha_i)}, \quad \rho\uc{n}_k \coloneqq \alpha_k \prod_{i=k+1}^{n}{(1-\alpha_i)}, \quad 1\leq k\leq n, \\
    \text{and}\quad & p_n \coloneqq (n+K_0)^{-\frac{a}{2}}, \qquad q_n \coloneqq (n+K_0)^{-\frac{1}{2}}, \qquad n \geq 0.
\end{align*}
We also set
\begin{align*}
    \varphi(t) \coloneqq \min \flbr{1, (\pi t)^{-\frac{1}{2}}},~t > 0, \quad\text{with } \varphi(0) \coloneqq 1.
\end{align*}

\subsection{Sample Path Bound}
\label{subsec:spath_bdd}

We first define an averaged noise process $\{\xi_n\}$ by $\xi_0=0$ and
\begin{align*}
    \xi_{n+1} = (1 - \alpha_{n+1}) \xi_n + \alpha_{n+1} M_{n+1}, \qquad \forall n \geq 0.
\end{align*}
Set $z_0=x_0$ and $z_n=x_n-\xi_n$ for $n\geq1$. Then,
\begin{align}
    z_{n+1} = x_{n+1} - \xi_{n+1} = (1 - \alpha_{n+1}) z_n + \alpha_{n+1} T z_n + \alpha_{n+1} \nu_n, \label{iter:z_n}
\end{align}
where $\nu_n \coloneqq T x_n - T z_n$. By non-expansivity of $T$, $\norm{\nu_n}\leq\norm{\xi_n}$. Equation~\eqref{iter:z_n} yields
\begin{align*}
    T z_n - z_n = \frac{z_{n+1} - z_n}{\alpha_{n+1}} - \nu_n,
\end{align*}
and, using $x_n=z_n+\xi_n$, we obtain the residual identity,
\begin{align}\label{Tx_n-x_n_bdd}
    T x_n - x_n = \frac{z_{n+1} - z_n}{\alpha_{n+1}} - \xi_n.
\end{align}
The next proposition establishes a useful sample path bound on $\norm{T x_n-x_n}$. It uses the technique to bound the residuals of inexact KM iterates from~\cite{bravo2019rates} and the noise averaging technique from~\cite{bravo2024stochastic}.

\begin{proposition}[Sample-path bound]\label{prop:samplepath_bdd}
    Fix $x\ust \in \fix(T)$ and define
    \begin{align*}
        \kappa_n \coloneqq 2 \norm{x_0 - x\ust} + \sum_{\ell = 0}^{n-1}{\alpha_{\ell+1} \norm{\xi_\ell}}, \qquad n \geq 0.
    \end{align*}
    Then, on every sample path, for every $n\geq1$,
    \begin{align*}
        \norm{T x_n - x_n} \leq \kappa_n \varphi(\tau_n) + 2 \sum_{i=1}^{n}{\alpha_i \norm{\xi_{i-1}} \varphi(\tau_n - \tau_i)} + 2 \norm{\xi_n}.
    \end{align*}
\end{proposition}
\begin{proof}
    Unrolling the recursion \eqref{iter:z_n} gives
    \begin{align*}
        z_n = \prod_{i=1}^{n}{(1 - \alpha_i)} z_0 + \sum_{i=1}^{n}{\alpha_i \br{\prod_{k=i+1}^{n}{(1 - \alpha_k)}} (Tz_{i-1} + \nu_{i-1})}.
    \end{align*}
    Denote $y_0 \coloneqq z_0$ and $y_i \coloneqq T z_{i-1} + \nu_{i-1}$, for all $i=1, 2, \ldots, n$, and recall $\rho\uc{n}_i$ from the notation. Let $0 \leq m < n$. Then,
    \begin{align*}
        &z_m - z_n = \sum_{i=0}^{m}{\rho\uc{m}_i y_i} - \sum_{i=0}^{n}{\rho\uc{n}_i y_i} = \sum_{i=0}^{m}{\sum_{j=m+1}^{n}{\rho\uc{m}_i \rho\uc{n}_j \br{y_i - y_j}}} \notag\\
        &= \sum_{i=1}^{m}{\sum_{j=m+1}^{n}{\rho\uc{m}_i \rho\uc{n}_j \br{T z_{i-1} - T z_{j-1} + \nu_{i-1} - \nu_{j-1}}}} + \sum_{j=m+1}^{n}{\rho\uc{m}_0 \rho\uc{n}_j \br{x_0 - T x_{j-1}}}.
    \end{align*}
    Taking norms, applying the triangle inequality, and using the non-expansivity of $T$, we obtain
    \begin{align}
        \norm{z_m - z_n} &\leq \sum_{i=1}^{m}{\sum_{j=m+1}^{n}{\rho_i\uc{m} \rho_j\uc{n} \br{\norm{z_{i-1} - z_{j-1}} + \norm{\nu_{i-1}} + \norm{\nu_{j-1}}}}} \notag \\
        &\quad + \sum_{j=m+1}^{n}{\rho_0\uc{m} \rho_j\uc{n} \norm{x_0 - Tx_{j-1}}}. \label{eq:zm-zn_bdd}
    \end{align}
    Recall that $\norm{\nu_k} \leq \norm{\xi_k}$. Fix $x\ust \in \fix(T)$. For every $k\geq0$, by \eqref{iter:z_n} and non-expansivity of $T$, we have,
    \begin{align*}
        \norm{z_{k+1} - x\ust} &= \norm{(1 - \alpha_{k+1})(z_k - x\ust) + \alpha_{k+1}(T z_k - T x\ust) + \alpha_{k+1}\nu_k} \notag\\
        &\leq (1-\alpha_{k+1}) \norm{z_k - x\ust} + \alpha_{k+1} \norm{T z_k - Tx\ust} + \alpha_{k+1} \norm{\nu_k} \notag\\
        &\leq (1-\alpha_{k+1}) \norm{z_k - x\ust} + \alpha_{k+1} \norm{z_k - x\ust} + \alpha_{k+1} \norm{\xi_k} \notag\\
        &= \norm{z_k - x\ust} + \alpha_{k+1} \norm{\xi_k}.
    \end{align*}
    Iterating this inequality gives $\norm{z_k - x\ust} \leq \norm{x_0 - x\ust} + \sum_{\ell=0}^{k-1}{\alpha_{\ell+1} \norm{\xi_\ell}}$. Consequently, for every $j\geq1$,
    \begin{align*}
        \norm{x_0 - T x_{j-1}} &\leq \norm{x_0 - x\ust} + \norm{T x\ust - T x_{j-1}} \\
        &\leq \norm{x_0 - x\ust} + \norm{x\ust - x_{j-1}} \\
        &\leq \norm{x_0 - x\ust} + \norm{x\ust - z_{j-1}} + \norm{\xi_{j-1}} \\
        &\leq 2 \norm{x_0 - x\ust} + \sum_{\ell=0}^{j-2}{\alpha_{\ell+1} \norm{\xi_\ell}} + \norm{\xi_{j-1}} = \kappa_{j-1} + \norm{\xi_{j-1}},
    \end{align*}
    where the last step follows from the definition of $\kappa_{j-1}$. Note that $\{\kappa_n\}$ is a nondecreasing sequence. Hence, for every $N\geq1$ and $1\leq j\leq N$,
    \begin{align}
        \norm{x_0 - T x_{j-1}} \leq \kappa_{N-1} + \norm{\xi_{j-1}}. \label{bdd:norm_x0-Txj}
    \end{align}

    \paragraph{Claim} Fix a sample path and $N\geq1$.~Set $w\uc{N}_{-1,k}=\kappa_{N-1}$ for all $k \leq N$, set $\xi_{-1}=0$, and for $0\le m\le n\le N$, define
    \begin{align*}
        w\uc{N}_{m,n} = \sum_{i=0}^{m}{\sum_{j=m+1}^{n}{\rho_i\uc{m} \rho_j\uc{n} \br{w\uc{N}_{i-1,j-1} + \norm{\xi_{i-1}} + \norm{\xi_{j-1}}}}}. 
    \end{align*}
    We claim that
    \begin{align}
        \norm{z_m - z_n} \leq w\uc{N}_{m,n} \label{bdd:zm-zn}
    \end{align}
    for all $0 \leq m \leq n \leq N$.

    \paragraph{Proof of Claim} Fix $0 \leq m \leq n \leq N$. Recall from \eqref{eq:zm-zn_bdd} that
    \begin{align*}
        \norm{z_m - z_n} &\leq \sum_{i=1}^{m}{\sum_{j=m+1}^{n}{\rho_i\uc{m} \rho_j\uc{n} \br{\norm{z_{i-1} - z_{j-1}} + \norm{\nu_{i-1}} + \norm{\nu_{j-1}}}}} \\
        &\qquad + \sum_{j=m+1}^{n}{\rho_0\uc{m} \rho_j\uc{n} \norm{x_0 - Tx_{j-1}}}.
    \end{align*}
    From the bound \eqref{bdd:norm_x0-Txj}, for every $1\leq j\leq N$,
    \begin{align*}
        \norm{x_0-Tx_{j-1}} \leq \kappa_{N-1}+\norm{\xi_{j-1}} = w\uc{N}_{-1,j-1}+\norm{\xi_{-1}}+\norm{\xi_{j-1}},
    \end{align*}
    since $\xi_{-1}=0$ and $w\uc{N}_{-1,k}=\kappa_{N-1},\forall k\leq N$.
    
    We prove the claim by induction on $n$. The case $n=0$ is immediate. Suppose the claim holds for all pairs $(i,j)$ with $0\leq i\leq j<n$, and fix $0\leq m\leq n\leq N$. If $m=n$, there is nothing to prove. If $m<n$, then for every $1\leq i\leq m<j\leq n$, the induction hypothesis gives
    \begin{align*}
        \norm{z_{i-1}-z_{j-1}} \leq w\uc{N}_{i-1,j-1}.
    \end{align*}
    Substituting this and the preceding bound on
    $\norm{x_0-Tx_{j-1}}$ into \eqref{eq:zm-zn_bdd}, we get
    \begin{align*}
        \norm{z_m-z_n} \leq \sum_{i=0}^{m}{\sum_{j=m+1}^{n}{\rho_i\uc{m}\rho_j\uc{n} \br{w\uc{N}_{i-1,j-1} + \norm{\xi_{i-1}} + \norm{\xi_{j-1}}}}} = w\uc{N}_{m,n}.
    \end{align*}
    This proves the claim.
    
    Fix $n \geq 1$ and apply the preceding claim with $N=n+1$. Applying~\cite[Proposition~1]{bravo2019rates} to the sequence $\{w\uc{n+1}_{m,k}\}_{0 \leq m < k \leq n+1}$, with terminal reward $\kappa_n$ and error bounds $\norm{\xi_{i-1}}$, we obtain that,
    \begin{align*}
        \frac{w\uc{n+1}_{n,n+1}}{\alpha_{n+1}} \leq \kappa_n \varphi(\tau_n) + 2 \sum_{i=1}^{n}{\alpha_i \norm{\xi_{i-1}} \varphi(\tau_n-\tau_i)} + \norm{\xi_n}.
    \end{align*}
    Combining \eqref{Tx_n-x_n_bdd}, \eqref{bdd:zm-zn} with $N=n+1$, and the preceding estimate gives
    \begin{align*}
        \norm{T x_n - x_n} \leq \kappa_n \varphi(\tau_n) + 2 \sum_{i=1}^{n}{\alpha_i \norm{\xi_{i-1}} \varphi(\tau_n - \tau_i)} + 2 \norm{\xi_n}, \qquad \forall n \geq 1.
    \end{align*}
    This proves the proposition.
\end{proof}

\subsection{Mean-Square Bound}
\label{subsec:ms_bdd}

Throughout this subsection and the next, $\beta_n(a)$ is the rate function defined in \eqref{def:beta}.

\begin{theorem}\label{thm:nonexp_sa_residual_rate}
    Suppose Assumptions~\ref{assum:map}, \ref{assum:mart}, and \ref{assum:stepsize} hold, and fix $x\ust\in\fix(T)$. The iterates generated by \eqref{def:iter} satisfy
    \begin{align*}
        \br{\bE\norm{T x_n - x_n}^2}^\frac{1}{2} = O(\beta_n(a)).
    \end{align*}
    Consequently, by Jensen's inequality, $\bE\norm{T x_n - x_n} = O(\beta_n(a))$. There exist positive constants $\mathfrak{c}$ and $C$, depending only on $a$, such that if $K_0^{a-1/2}\ge \mathfrak{c} \sigma\sqrt{C_d}$, then for all $n\ge1$,
    \begin{align*}
        \left(\bE\norm{Tx_n-x_n}^2\right)^{1/2} \leq C(1+\norm{x_0-x\ust})(1+\sigma\sqrt{C_d})\,\beta_n(a),
    \end{align*}
    where $C_d$ depends only on $d$ and the choice of norm.
\end{theorem}
\begin{proof}
    Define
    \begin{align*}
        u_n\coloneqq \br{\bE[\norm{\xi_n}^2]}^{1/2}, n\geq 0.
    \end{align*}
    Recall that $\xi_n = (1-\alpha_n) \xi_{n-1} + \alpha_n M_n$, with $\xi_0 = 0$. Unrolling the recursion gives $\xi_n = \sum_{i=1}^{n}{\rho_i\uc{n}M_i}$, where, as before, $\rho_i\uc{n} = \alpha_i\prod_{k=i+1}^{n}{(1-\alpha_k)}$.
    
    Since $\rho\uc{n}_k$ is deterministic, $x_{k-1}$ is $\cF_{k-1}$-measurable, and $\bE[M_k\mid \cF_{k-1}]=0$, we have $\bE[\rho\uc{n}_k M_k \mid \cF_{k-1}]=0$.~Thus, $\{\rho\uc{n}_k M_k\}_{k=1}^n$ is an $\bR^d$-valued martingale difference sequence with respect to $\{\cF_k\}$. By Lemma~\ref{lem:finite_dim_martingale_ineq}, there exists a constant $C_d > 0$ such that,
    \begin{align*}
        u_n^2 = \bE\norm{\sum_{k=1}^{n}{\rho\uc{n}_k M_k}}^2
        \leq C_d \sum_{k=1}^{n}{\bE\norm{\rho\uc{n}_k M_k}^2}.
    \end{align*}
    $C_d$ depends on $d$ and the choice of norm, for example, by orthogonality of martingale difference terms, $C_d = 1$, if $\norm{\cdot} = \norm{\cdot}_2$. Also, by Corollary~\ref{cor:15prime-logd}, $C_d = O(\log(2d))$, if $\norm{\cdot} = \norm{\cdot}_p$, $p \in (2,\infty]$. 
    
    For any $n \geq 1$,
    \begin{align}
        u_n^2 &\leq C_d \sum_{k=1}^{n}{\br{\rho\uc{n}_k}^2\bE\norm{M_k}^2} = C_d \sum_{k=1}^{n}{\br{\rho\uc{n}_k}^2
        \bE\br{\bE\left[\norm{M_k}^2\mid \cF_{k-1}\right]
        }} \notag\\
        &\leq \sigma^2 C_d \sum_{k=1}^{n}{\br{\rho\uc{n}_k}^2
        \br{1+\bE\norm{T x_{k-1}-x_{k-1}}^2}}, \label{bdd_un_inmdt}
    \end{align}
    where the second step follows from the tower property of conditional expectation, and the last step follows from Assumption~\ref{assum:mart}. Taking the square root on both sides above, we obtain
    \begin{align}
        u_n &\stackrel{(a)}{\leq} \sigma \sqrt{C_d} \br{\sum_{k=1}^{n}{\br{\rho\uc{n}_k}^2}}^\frac{1}{2} \br{1 + \max_{1 \leq k \leq n}{\br{\bE\norm{T x_{k-1}-x_{k-1}}^2}^{1/2}}} \notag \\
        &\stackrel{(b)}{\leq} \sigma \sqrt{C_d} C' p_n \br{1 + \max_{1 \leq k \leq n}{\br{\bE\norm{T x_{k-1} - x_{k-1}}^2}^{1/2}}}, \label{eq:un_bound}
    \end{align}
    where $(a)$ follows from the fact that $\sqrt{1+x^2} \leq (1+x)$ for $x\geq 0$. Further, $(b)$ follows from Corollary~\ref{cor:bdd_p_q}, and $C'$ is a constant that does not depend on $C_d$, $d$, $\sigma$, or $K_0$, though the value of $C'$ may change from one step to another.
    
    Taking the $L^2$ norm in the bound of Proposition~\ref{prop:samplepath_bdd} and applying Minkowski's inequality gives
    \begin{align}
        \br{\bE\norm{T x_n - x_n}^2}^{1/2} &\leq 2\norm{x_0 - x\ust}\varphi(\tau_n) + \sum_{k=1}^{n}{\alpha_k u_{k-1} \br{\varphi(\tau_n) + 2 \varphi(\tau_n-\tau_k)}} + 2 u_n.\label{bdd:res_pre}
    \end{align}
    Using \eqref{eq:un_bound} in the above, we have that for $n \geq 1$,
    \begin{align}
        \br{\bE\norm{T x_n - x_n}^2}^{1/2} &\leq 2 \norm{x_0 - x\ust} \varphi(\tau_n) \notag\\
        &\quad + \sigma \sqrt{C_d} C' \br{1 + \max_{0\leq k\leq n-1}{\br{\bE\norm{T x_k - x_k}^2}^{1/2}}} A_n, \label{bdd:res_itmd}
    \end{align}
    where
    \begin{align}
        A_n &\coloneqq \varphi(\tau_n)\sum_{k=1}^{n}\alpha_k p_{k-1} + 2\sum_{k=1}^{n}\alpha_k p_{k-1}\varphi(\tau_n-\tau_k) + 2 p_n, ~ n \geq 1. \label{def:An}
    \end{align}
    
    Lemmas~\ref{lem:phi_bdd} and~\ref{lem:bdd_An} bound both $\varphi(\tau_n)$ and $A_n$ by $C\beta_n(a)$, which tends to zero. Choose $N_0$ so that $C'\sigma\sqrt{C_d}A_n\le1/2$ for every $n\ge N_0$. Whenever the root-mean-square residual attains a new running maximum at such an $n$, $\varphi\le1$ bounds it by $4\norm{x_0-x\ust}+1$. The earlier residuals have finite second moments by finiteness of $N_0$. Hence there exists a finite $C_{\max}$ such that $\sup_{n \geq 0}\bigl(\bE\norm{T x_n - x_n}^2\bigr)^{1/2} \leq C_{\max}$. Substituting this bound into \eqref{bdd:res_itmd}, and using the bounds on $\varphi(\tau_n)$ and $A_n$ from Lemma~\ref{lem:phi_bdd} and Lemma~\ref{lem:bdd_An}, respectively, we obtain
    \begin{align*}
        \br{\bE\norm{T x_n - x_n}^2}^{1/2} \leq C' \br{2 \norm{x_0 - x\ust} + \sigma \sqrt{C_d} \br{1 + C_{\max}}} \beta_n(a).
    \end{align*}
    By Lemma~\ref{lem:bdd_An}, $A_n\le C K_0^{1/2-a}$ uniformly for $n\ge1$. For sufficiently large $\mathfrak{c}$ depending only on $a$, the condition $K_0^{a-1/2} \geq \mathfrak{c} \sigma\sqrt{C_d}$ makes $C'\sigma\sqrt{C_d}A_n\le1/2$ from the first iteration. Since $\norm{Tx_0-x_0}\le2\norm{x_0-x\ust}$, the running-maximum argument allows $C_{\max}=4\norm{x_0-x\ust}+1$. Substitution into the preceding rate estimate gives the claimed polynomial prefactor.
\end{proof}

\subsection{High-Probability Bound}
\label{subsec:hp_bdd}

The sample-path bound in Proposition~\ref{prop:samplepath_bdd} controls the residual whenever the averaged noise is small. We show that the probability of the noise first exceeding its bound at time $n$ is summable over $n$.

\begin{theorem}[High-probability bound]\label{thm:hp_residual_as}
    Let iteration~\eqref{def:iter} satisfy Assumptions~\ref{assum:map}, \ref{assum:mart_as}, and \ref{assum:stepsize}. Fix $x\ust\in\fix(T)$ and $\delta\in(0,1)$. Choose norm comparison constants satisfying
    \begin{align}\label{eq:norm_comparison}
       \norm{v}_\infty\le C_\infty\norm{v},\qquad
       \norm{v}\le\widetilde C_\infty\norm{v}_\infty,\qquad v\in\bR^d,
    \end{align}
    and write $\Lambda_\infty=C_\infty\widetilde C_\infty$. Let $L_n$ and $\ell_0$ be given by~\eqref{def:Ln} with $|\cS||\cA|$ replaced by $d$. There exist positive constants $\mathfrak{c}$ and $C$, depending only on $a$, such that if $K_0^{a-1/2}\ge \mathfrak{c} \sigma\Lambda_\infty\ell_0$, then with probability at least $1-\delta$, simultaneously for all $n\ge1$,
    \begin{align*}
        \norm{Tx_n-x_n}\le C\norm{x_0-x\ust} \left(\frac{K_0}{n+K_0}\right)^{(1-a)/2} + C\sigma\Lambda_\infty L_n\beta_n(a).
    \end{align*}
\end{theorem}
\begin{remark}
    For $\norm{\cdot}=\norm{\cdot}_p$ with $p\in[1,\infty]$ one may take $C_\infty=1$ and $\widetilde C_\infty=d^{1/p}$; in particular, $\Lambda_\infty=1$ when $\norm{\cdot}=\norm{\cdot}_\infty$.
\end{remark}

\begin{proof}
    For $n\ge 0$, define the residual event $E_n$ and the averaged-noise event $F_n$ by
    \begin{align*}
        E_n &= \left\{\norm{Tx_n-x_n}\le 1+\frac{16}{\sqrt{\pi}}\norm{x_0-x\ust}\left(\frac{K_0}{n+K_0}\right)^{(1-a)/2}\right\},\\
        F_n &= \left\{\norm{\xi_n}\le u_n\right\}, \qquad u_n = c_0\sigma\Lambda_\infty L_n\left(p_n+\norm{x_0-x\ust}K_0^{(1-a)/2}q_n\right).
    \end{align*}
    Here $c_0$ is the constant determined by the concentration bound below and depends only on $a$. Non-expansivity gives $\norm{Tx_0-x_0}\le 2\norm{x_0-x\ust}$, so $E_0$ holds. The event $F_0$ holds because $\xi_0=0$. We show that if the noise bounds hold through time $n$, then so do the residual bounds. We then bound the probability that $F_n$ fails for any $n$.
    
    \emph{From noise to residuals.}
    Fix $n\ge 1$ and suppose $F_0,\ldots,F_n$ hold. In Proposition~\ref{prop:samplepath_bdd}, substitute $u_j$ for each $\norm{\xi_j}$. Define
    \begin{align}
        \begin{split}
            \widehat A_n &\coloneqq \varphi(\tau_n)\sum_{k=1}^n\alpha_k p_{k-1}L_{k-1} + 2\sum_{k=1}^n\alpha_k p_{k-1}L_{k-1}\varphi(\tau_n-\tau_k)+2p_nL_n, \\
            \widehat B_n &\coloneqq \varphi(\tau_n)\sum_{k=1}^n\alpha_k q_{k-1}L_{k-1} + 2\sum_{k=1}^n\alpha_k q_{k-1}L_{k-1}\varphi(\tau_n-\tau_k)+2q_nL_n.
        \end{split}
        \label{def:Bn_log}
    \end{align}
    Collecting the terms with $p_j L_j$ and $q_j L_j$ separately, on $\bigcap_{j=0}^n F_j$,
    \begin{equation}
     \norm{Tx_n-x_n}\le 2\norm{x_0-x\ust}\varphi(\tau_n)
       +c_0\sigma\Lambda_\infty\left(\widehat A_n+\norm{x_0-x\ust}K_0^{(1-a)/2}\widehat B_n\right).
     \label{eq:hp_residual_on_noise_events}
    \end{equation}
    Choose $\mathfrak{c}$ sufficiently large in terms of $a$ alone. By Lemma~\ref{lem:bdd_weighted_convolutions}, the offset condition then gives $c_0\sigma\Lambda_\infty\widehat A_n \leq 1$. Further, from Lemmas~\ref{lem:phi_bdd} and~\ref{lem:bdd_weighted_convolutions}, we obtain that the rest of the terms in \eqref{eq:hp_residual_on_noise_events} are bounded above by $\frac{16}{\sqrt{\pi}} \norm{x_0-x\ust}\left(\frac{K_0}{n+K_0}\right)^{\frac{1-a}{2}}$. Adding these bounds yields the threshold in $E_n$. Applying this implication at each time up to $n$ yields
    \begin{equation}
     \bigcap_{j=0}^n F_j \ \subseteq\ \bigcap_{j=0}^n E_j .
     \label{eq:hp_noise_implies_residual}
    \end{equation}
    
    Fix $n\ge1$. Define $\widetilde\xi_n\coloneqq\sum_{k=1}^n \rho_k\uc{n} M_k\ind{E_{k-1}}$. If $F_0,\ldots,F_{n-1}$ hold, then~\eqref{eq:hp_noise_implies_residual} gives $E_0,\ldots,E_{n-1}$.
    On these paths, $\widetilde\xi_n=\xi_n$. In particular,
    \begin{equation}
        \bigg(\bigcap_{j=0}^{n-1}F_j\bigg)\cap F_n^c \subseteq \left\{\norm{\widetilde\xi_n}>u_n\right\}. \label{eq:hp_first_failure}
    \end{equation}
    We can bound the probability on the right over the entire sample space.
    Since $E_{k-1}$ is $\cF_{k-1}$-measurable, the truncated summands remain martingale differences.
    By Assumption~\ref{assum:mart_as} and~\eqref{eq:norm_comparison}, each coordinate of the $k$th summand is bounded in absolute value by the deterministic quantity
    \[
     c_{n,k}=C_\infty\sigma\rho_k\uc{n}\left(2+\frac{16}{\sqrt{\pi}}\norm{x_0-x\ust}\left(\frac{K_0}{k-1+K_0}\right)^{(1-a)/2}\right).
    \]
    Indeed, on $E_{k-1}$ we have $\norm{M_k}\le\sigma(1+\norm{Tx_{k-1}-x_{k-1}})$, and outside $E_{k-1}$ the summand is zero.
    Corollary~\ref{cor:bdd_p_q} and $k-1+K_0\ge(k+K_0)/2$ give
    \[
     \left(\sum_{k=1}^n c_{n,k}^2\right)^{1/2}
     \le C C_\infty\sigma\left(p_n+\norm{x_0-x\ust}K_0^{(1-a)/2}q_n\right).
    \]
    Apply Lemma~\ref{lem:ah_ineq} to both sides for each coordinate and take a union bound over the $d$ coordinates.
    Using $\norm{\widetilde\xi_n}\le\widetilde C_\infty\norm{\widetilde\xi_n}_\infty$ and choosing $c_0\ge\sqrt{2}C$ in $u_n$, we obtain
    \[
     \bP\left(\norm{\widetilde\xi_n}>u_n\right)
     \le 2d\exp(-L_n^2)=\frac{6\delta}{\pi^2n^2}.
    \]
    Since $F_0$ holds on every path, the event that any $F_n$ fails is the disjoint union over its first failure time. By~\eqref{eq:hp_first_failure},
    \[
     \bP\left(\bigcup_{n\ge1}F_n^c\right)
     =\sum_{n\ge1}\bP\left(\left(\bigcap_{j=0}^{n-1}F_j\right)\cap F_n^c\right)
     \le\sum_{n\ge1}\frac{6\delta}{\pi^2 n^2}=\delta.
    \]
    Hence, with probability at least $1-\delta$,~\eqref{eq:hp_residual_on_noise_events} holds for every $n\ge1$.
    On this event, use of the sharper bound for $\widehat A_n$ from Lemma~\ref{lem:bdd_weighted_convolutions}, along with the bound on the rest of the terms used earlier, completes the proof.
\end{proof}

\section{Application to Synchronous RVI Q-Learning}
\label{sec:main_proof}

\subsection{The Centered Bellman Operator and the RVI Iterates}

Define the Bellman operator $B: \bR^{\cS\times \cA} \to \bR^{\cS\times \cA}$ by
\begin{align*}
    (B Q)(s,a) \coloneqq \sum_{s'\in \cS}{p(s,a,s') \br{r(s,a,s') + V_Q(s')}},
\end{align*}
and define the RVI map $H$ such that $H Q \coloneqq B Q - f(Q) \bo$. The synchronous RVI $Q$-learning update~\eqref{eq:sync_rvi_q_learning_sa} can alternatively be written as
\begin{align}
    Q_{n+1}&=Q_n + \alpha_{n+1} \br{H Q_n - Q_n + M_{n+1}(Q_n)}, \quad \text{where} \notag\\
    M_{n+1}(Q) &\coloneqq \widehat{B}_{n+1} Q - B Q, \quad\mbox{with}\quad  (\widehat{B}_{n+1} Q)(s,a) \coloneqq r(s,a,Y_{s,a}^{n+1})+V_{Q}(Y_{s,a}^{n+1}). \label{def:rvi_martingale_noise}
\end{align}
For the analysis, replace $f(Q)$ by the optimal average reward, $J\ust$, and define the centered-Bellman operator $\bar H Q\coloneqq BQ-J\ust\bo$. Its fixed points are precisely the solutions $Q$ of the AROE~\eqref{eq:rvi_aroe} with gain $J\ust$. Lemma~\ref{lem:rvi_maps_nonexp} in Appendix~\ref{sec:pro_amdp} shows that $H$ is non-expansive in the span seminorm and $\bar H$ is non-expansive in the sup-norm. Define the auxiliary iteration
\begin{align}
    \bar{Q}_{n+1} = \bar{Q}_n + \alpha_{n+1} \br{\bar{H} \bar{Q}_n - \bar{Q}_n + M_{n+1}(\bar{Q}_n)}, \label{rvi_km_iter}
\end{align}
where $\bar{Q}_0 = Q_0$. The auxiliary process $\{\bar{Q}_n\}$ is constructed on the same probability space and uses the same samples $Y^{n+1}_{s,a}$ as \eqref{eq:sync_rvi_q_learning_sa}. Note that the knowledge of $J\ust$ is not available to the agent. Hence, this iteration cannot be used to learn $Q\ust$ and will be used only for analysis. It turns out that $\norm{Q_n - H Q_n}_{\rm sp} \leq 2 \norm{\bar{Q}_n - \bar{H} \bar{Q}_n}_{\infty}$, which is the next lemma.
\begin{lemma}\label{lem:equiv_iter}
    $\norm{Q_n - H Q_n}_{\rm sp} \leq 2 \norm{\bar{Q}_n - \bar{H} \bar{Q}_n}_{\infty}$.
\end{lemma}
\begin{proof}
    We first show that $Q_n - \bar{Q}_n \in \operatorname{span}(\bo)$ using induction. The base case is trivial. Assume the induction hypothesis, $\bar{Q}_n = Q_n + c_n \bo$, for some $c_n \in \bR$. Then,
    \begin{align*}
        \bar{Q}_{n+1}(s,a) &= \bar{Q}_n(s,a) + \alpha_{n+1} \br{r(s,a,Y_{s,a}^{n+1}) + V_{\bar{Q}_n}(Y_{s,a}^{n+1}) - \bar{Q}_n(s,a) - J\ust} \\
        &= Q_n(s,a) + c_n + \alpha_{n+1} \Bigl[r(s,a,Y_{s,a}^{n+1}) + V_{Q_n}(Y_{s,a}^{n+1}) \\
        &\qquad - Q_n(s,a) - f(Q_n) + (f(Q_n) - J\ust)\Bigr] \\
        &= Q_{n+1}(s,a) + c_n + \alpha_{n+1} (f(Q_n) - J\ust).
    \end{align*}
    Since $c_{n+1} \coloneqq c_n + \alpha_{n+1} (f(Q_n) - J\ust)$ does not depend on $(s,a)$, the claim follows.

     Note that $\bar Q_n-\bar H\bar Q_n = Q_n + c_n \bo - B (Q_n + c_n \bo) + J\ust\bo = Q_n - B Q_n + J\ust \bo$, and $Q_n - H Q_n = Q_n - B Q_n + f(Q_n) \bo$. These two vectors differ by a multiple of $\bo$, hence their span seminorms are equal, i.e., $\norm{\bar{Q}_n - \bar{H} \bar{Q}_n}_{\rm sp} = \norm{Q_n - H Q_n}_{\rm sp}$. The proof is then complete due to the fact that $\norm{\cdot}_{\rm sp} \leq 2\norm{\cdot}_\infty$.
\end{proof}

\subsection{Sampling Noise}

To apply the bounds of Section~\ref{sec:nonexp_sa} to~\eqref{rvi_km_iter}, we verify the noise conditions for the centered Bellman operator. A standard SA growth condition controls the conditional second moment by a multiple of $1+\|Q\|_\infty^2$~\cite{borkar}. The residual bounds in Section~\ref{sec:nonexp_sa} require control in terms of the residual itself. The following proposition bounds the sampling noise in terms of the hitting-time parameter $D$ from~\eqref{def:D} and the current span residual. Its proof is in Appendix~\ref{sec:pro_amdp}.

For $n\geq0$, let $\cG_n\coloneqq\sigma\br{Q_0,\, Y^m_{s,a} : 1\leq m\leq n,\ (s,a)\in\cS\times\cA}$. The iterates $Q_n$ and $\bar Q_n$ are $\cG_n$-measurable.

\begin{proposition}\label{prop:rviq_noise_residual_bound}
    Suppose Assumption~\ref{assum:wc} holds.
    For every $n\geq 0$ and every $\cG_n$-measurable $Q\in\bR^{\cS\times\cA}$ with $\bE\norm{Q}_\infty^2<\infty$, almost surely,
    \begin{align*}
        \bE\sqbr{M_{n+1}(Q)\mid\cG_n} &= 0, \quad \text{and}\quad \norm{M_{n+1}(Q)}_\infty  \leq 1+2D\br{1+\norm{Q-\ol H Q}_{\rm sp}}.
    \end{align*}
    In particular, with $\sigma^2=(1+2D)^2+16D^2$, almost surely,
    \begin{align*}
        \bE\sqbr{\norm{M_{n+1}(Q)}_\infty^2\mid\cG_n}
        \leq \sigma^2\br{1+\norm{Q-\ol H Q}_\infty^2}.
    \end{align*}
\end{proposition}

\subsection{From the Residual to Policy Suboptimality}
\label{subsec:policy_loss_proof}

The Bellman span residual controls the suboptimality of a greedy policy, i.e.,
\begin{align}\label{eq:residual_policy_error}
    J\ust-J(\pi_Q,s) \leq \|Q-BQ\|_{\rm sp} = \|Q-HQ\|_{\rm sp}, \quad \mbox{for every } s\in \cS.
\end{align}
See~\cite[Proposition~2.1]{lee2025near} for a proof.

\begin{proof}[Proof of Theorem~\ref{thm:rvi_q_learning_convergence}]
    Let $d\coloneqq|\cS||\cA|$. Iteration~\eqref{rvi_km_iter} is the same as~\eqref{def:iter} with $x_n=\bar{Q}_n$, $T=\ol H$ and $M_{n+1}=M_{n+1}(\ol Q_n)$. By Lemma~\ref{lem:rvi_maps_nonexp} and $Q\ust\in\fix(\ol H)$, Assumption~\ref{assum:map} holds with $\norm{\cdot}_\infty$ in place of $\norm{\cdot}$. Proposition~\ref{prop:rviq_noise_residual_bound}, together with $\norm{\cdot}_{\rm sp}\leq2\norm{\cdot}_\infty$ and the Cauchy--Schwarz inequality, gives Assumption~\ref{assum:mart_as}, and hence Assumption~\ref{assum:mart}, with $\sigma^2=(1+2D)^2+16D^2$. By~\eqref{eq:residual_policy_error} and Lemma~\ref{lem:equiv_iter},
    \begin{align}
        0 \leq \Delta_n \leq 2\norm{\ol Q_n-\ol H\ol Q_n}_\infty.\label{eq:policy_residual_transfer}
    \end{align}
    The expectation bounds follow from Theorem~\ref{thm:nonexp_sa_residual_rate} with $C_d=2e\log(2d)$ (Corollary~\ref{cor:15prime-logd}) and Jensen's inequality. The high-probability bound follows from Theorem~\ref{thm:hp_residual_as} with $\Lambda_\infty=1$.
\end{proof}

\section{Conclusion}
\label{sec:conclusion}

With stepsize exponent $a=2/3$, synchronous RVI $Q$-learning on weakly communicating MDPs gives the greedy policy with respect to the last $Q$-iterate an expected suboptimality of $O((1+\log(n)) n^{-1/6})$. At fixed confidence, the policy suboptimality is $O((1+\log(n))^{3/2}n^{-1/6})$ uniformly over time. The analysis uses an almost-sure bound on the sampling noise in terms of the hitting-time parameter $D$ and the span residual. The underlying stochastic KM results cover all polynomial stepsize exponents in $(1/2,1)$ and give explicit prefactors under sufficient offset conditions. The proof combines the noise averaging of~\cite{bravo2024stochastic} with a running-maximum argument in the mean-squared case and an induction on a sequence of good events in the high-probability case.

The horizon-dependent construction in Theorem~\ref{thm:rvi_policy_lower} shows that these rates are tight in $n$ up to logarithmic factors for every $a\in[2/3,1)$, and in particular that the $n^{-1/6}$ rate at $a=2/3$ cannot be improved for this stepsize. The sharp exponent for fixed cardinalities and the best worst-case rate over stepsize schedules on stochastic MDPs remain open. Another direction is to analyze asynchronous RVI $Q$-learning~\cite{abounadi2001learning}, which can use a single trajectory in place of a generative model.

\subsection*{Disclosure of AI Use}
The authors used OpenAI Codex and Claude Code to assist with writing and editing the manuscript. The authors have independently verified all results, proofs, and references and take full responsibility for the content of the paper.

\appendix
\section{Properties Related to Average-Reward MDPs}
\label{sec:pro_amdp}

\subsection{Non-Expansiveness of \texorpdfstring{$H$ and $\ol{H}$}{H and Hbar}}
\begin{lemma}\label{lem:rvi_maps_nonexp}
    For every $Q,Q'\in\bR^{\cS\times\cA}$,
    \begin{align}
        \norm{HQ-HQ'}_{\rm sp} &\leq \norm{Q-Q'}_{\rm sp},~ \mbox{ and} \label{eq:H_span_nonexp}\\
        \norm{\ol{H}Q-\ol{H}Q'}_{\infty} &\leq \norm{Q-Q'}_{\infty}. \label{eq:Hbar_sup_nonexp}
    \end{align}
    Thus, $H$ is non-expansive with respect to the span seminorm, and $\ol{H}$ is non-expansive with respect to the sup-norm.
\end{lemma}

\begin{proof}
    Let $\underline\Delta$ and $\ol\Delta$ be the minimum and maximum entries of $Q-Q'$. Then $\underline\Delta\leq V_Q(s)-V_{Q'}(s)\leq\ol\Delta$ for every $s$. Since $(BQ-BQ')(s,a)=\sum_{s'}p(s,a,s')\bigl(V_Q(s')-V_{Q'}(s')\bigr)$, every entry of $BQ-BQ'$ lies in $[\underline\Delta,\ol\Delta]$. Hence $\norm{BQ-BQ'}_{\rm sp}\leq\norm{Q-Q'}_{\rm sp}$ and $\norm{BQ-BQ'}_\infty\leq\norm{Q-Q'}_\infty$. Since $HQ-HQ'$ differs from $BQ-BQ'$ by a multiple of $\bo$ and $\ol HQ-\ol HQ'=BQ-BQ'$, \eqref{eq:H_span_nonexp} and~\eqref{eq:Hbar_sup_nonexp} follow.
\end{proof}

\subsection{Bounded Hitting Time of Weakly Communicating MDPs}
\begin{lemma}\label{lem:bounded_hitting_time}
    Suppose that Assumption~\ref{assum:wc} holds. Recall that $\Pi_{\rm SD}$ denotes the set of all stationary deterministic policies, and
    \begin{align*}
        \tau_A &= \inf\{t\geq 0:S_t \in A\}, \qquad \tau_{s'} = \tau_{\{s'\}}, \\
        D &= \max\flbr{\max_{s \neq s' \in \cS_{\rm c}}{\min_{\pi\in\Pi_{\mathrm{SD}}}{\bE_s^\pi[\tau_{s'}]}},~ \max_{\pi\in\Pi_{\mathrm{SD}}}{\max_{s\in\cS_{\rm t}}{\bE_s^\pi[\tau_{\cS_{\rm c}}]}}}.
    \end{align*}
    Then, $D <\infty$.
\end{lemma}

\begin{proof}
    Since $\cS$ and $\cA$ are finite, $p_{\min} \coloneqq \min\flbr{p(s,a,s') : p(s,a,s')>0} > 0$ and the set $\Pi_{\mathrm{SD}}$ is finite. We bound the two terms in the definition of $D$ separately.

    Consider first two distinct states $s,s'\in\cS_{\rm c}$. By Assumption~\ref{assum:wc}, $s'$ is accessible from every state of $\cS_{\rm c}$, and, since $\cS_{\rm c}$ is closed, every positive-probability path starting in $\cS_{\rm c}$ stays in $\cS_{\rm c}$. Let $d(u)$ denote the length of a shortest such path from $u\in\cS_{\rm c}$ to $s'$, so that $d(u)\leq |\cS_{\rm c}|-1$. Define $\pi\in\Pi_{\mathrm{SD}}$ by choosing, for each $u\in\cS_{\rm c}\setminus\{s'\}$, an action $\pi(u)$ for which $p(u,\pi(u),v)>0$ for some $v$ with $d(v)=d(u)-1$, and arbitrarily on the remaining states. Following $d(u)$ such distance-decreasing transitions,
    \begin{align*}
        \bP_u^\pi\!\left(\tau_{s'} \leq |\cS_{\rm c}|\right) \geq p_{\min}^{d(u)} \geq p_{\min}^{|\cS_{\rm c}|} =: \eta > 0, \qquad u \in \cS_{\rm c}.
    \end{align*}
    Since $\cS_{\rm c}$ is closed, the chain remains in $\cS_{\rm c}$, so the Markov property gives $\bP_s^\pi(\tau_{s'} > k|\cS_{\rm c}|) \leq (1-\eta)^k$ for every integer $k \geq 0$, and hence
    \begin{align*}
        \min_{\pi'\in\Pi_{\mathrm{SD}}}{\bE_s^{\pi'}[\tau_{s'}]} \leq \bE_s^\pi[\tau_{s'}] = \sum_{t=0}^{\infty}{\bP_s^\pi\!\left(\tau_{s'}>t\right)} \leq |\cS_{\rm c}| \sum_{k=0}^{\infty}{(1-\eta)^k} = \frac{|\cS_{\rm c}|}{\eta} <\infty.
    \end{align*}

    Consider next $\pi\in\Pi_{\mathrm{SD}}$ and $s\in\cS_{\rm t}$. By Assumption~\ref{assum:wc}, every state of $\cS_{\rm t}$ is transient under $\pi$, so the chain visits $\cS_{\rm t}$ finitely often almost surely and therefore enters $\cS_{\rm c}=\cS\setminus\cS_{\rm t}$ almost surely. In particular, there is a positive-probability path from $s$ to $\cS_{\rm c}$ under $\pi$, and a shortest one visits distinct states of $\cS_{\rm t}$, so its length is at most $|\cS_{\rm t}|$. Hence $\bP_s^\pi(\tau_{\cS_{\rm c}} \leq |\cS_{\rm t}|) \geq p_{\min}^{|\cS_{\rm t}|}$ for every $s\in\cS_{\rm t}$ and every $\pi\in\Pi_{\mathrm{SD}}$, and the geometric tail argument above gives
    \begin{align*}
        \bE_s^\pi[\tau_{\cS_{\rm c}}] \leq |\cS_{\rm t}| \, p_{\min}^{-|\cS_{\rm t}|} < \infty.
    \end{align*}

    Since $\cS$ and $\Pi_{\mathrm{SD}}$ are finite, taking the maxima in the definition of $D$ preserves finiteness, and we obtain $D<\infty$. This concludes the proof.
\end{proof}

\subsection{Growth condition: Proof of Proposition~\ref{prop:rviq_noise_residual_bound}}
\begin{proof}
    Conditional on $\cG_n$, each coordinate of $\widehat B_{n+1}Q$ has mean $(BQ)(s,a)$ and lies in an interval of length at most $1+\norm{V_Q}_{\rm sp}$. Indeed, the reward is in $[0,1]$ and the sampled next-state value lies between $\min V_Q$ and $\max V_Q$. Hence $\bE[M_{n+1}(Q)\mid\cG_n]=0$ and $\norm{M_{n+1}(Q)}_\infty\leq 1+\norm{V_Q}_{\rm sp}$ almost surely.

    Fix $Q$ and set $\delta(Q)=\norm{Q-BQ}_{\rm sp}=\norm{Q-\ol H Q}_{\rm sp}$.
    Choose $\lambda_Q$ as the midpoint of the range of $Q - B Q$ and let
    \begin{align*}
        \varepsilon_Q(s,a) \coloneqq Q(s,a) - B Q(s,a) - \lambda_Q.
    \end{align*}
    Observe that $|\varepsilon_Q(s,a)| \leq \frac{\delta(Q)}{2}$. Let $\pi_Q\in\Pi_{\rm SD}$ be a greedy policy for $Q$. Denote
    \begin{align*}
        h_Q(s) \coloneqq \bar{r}_{\pi_Q}(s) + \lambda_Q + \varepsilon_Q(s,\pi_Q(s)),
    \end{align*}
    where $\ol{r}_{\pi_Q}(s) \coloneqq \sum_{s' \in \cS}{p(s,\pi_Q(s),s') r(s,\pi_Q(s),s')}$, for all $s \in \cS$.~Then, 
    \begin{align}
        V_Q = P_{\pi_Q} V_Q + h_Q. \label{eq:rvi_poisson_equation}
    \end{align}
    The bounds $0\leq\bar r_{\pi_Q}(s) \leq 1,~\forall s$ and $|\varepsilon_Q(s,\pi_Q(s))|\leq\delta(Q)/2,~\forall s$ give
    \[
        \lambda_Q-\delta(Q)/2\leq h_Q(s)\leq 1+\lambda_Q+\delta(Q)/2,\quad \forall s.
    \]
    By \eqref{eq:rvi_poisson_equation}, the mean of $h_Q$ under any stationary distribution of $P_{\pi_Q}$ is zero. Thus the lower endpoint is nonpositive, and the upper endpoint is nonnegative.

    Let $u,v$ minimize and maximize $V_Q$ on $\cS_{\rm c}$, respectively. For any $\pi\in\Pi_{\rm SD}$, the inequality $V_Q(s)\geq Q(s,\pi(s))$ and nonnegativity of the expected reward give
    \[
        V_Q(s)\geq (P_\pi V_Q)(s)+\lambda_Q-\delta(Q)/2.
    \]
    Starting at $u$, take a policy minimizing the expected time to hit $v$. Summing this inequality until $\tau_v$ gives
    \[
        V_Q(v)-V_Q(u)\leq \bigl(\delta(Q)/2-\lambda_Q\bigr)\bE_u^\pi[\tau_v]
        \leq D\bigl(1+\delta(Q)\bigr).
    \]
    Here, $0\leq\delta(Q)/2-\lambda_Q\leq1+\delta(Q)$, since the lower endpoint $\lambda_Q-\delta(Q)/2$ is nonpositive and the upper endpoint $1+\lambda_Q+\delta(Q)/2$ is nonnegative. If $u=v$, the hitting time is zero.

    Starting at any $s$, sum \eqref{eq:rvi_poisson_equation} under $\pi_Q$ until $\tau_{\cS_{\rm c}}$. The terminal value lies between $V_Q(u)$ and $V_Q(v)$. Since the expected hitting time is at most $D$, the signs of the two endpoints give
    \begin{align*}
        V_Q(u)+D\bigl(\lambda_Q-\delta(Q)/2\bigr)
        \leq V_Q(s)\leq V_Q(v)+D\bigl(1+\lambda_Q+\delta(Q)/2\bigr).
    \end{align*}
    Both stopped sums follow by truncating the hitting time at $m$ and letting $m\to\infty$. The terminal values are bounded, and a constant times the integrable hitting time dominates the accumulated drift by Lemma~\ref{lem:bounded_hitting_time}.

    Subtracting the endpoints cancels $\lambda_Q$ and yields
    \[
        \norm{V_Q}_{\rm sp}\leq V_Q(v)-V_Q(u)+D(1+\delta(Q))
        \leq 2D(1+\delta(Q)).
    \]
    The two uses of $D$ bound the time to hit $v$ within $\cS_{\rm c}$ and the time to enter $\cS_{\rm c}$, respectively. With the first paragraph, this gives the bound on $\norm{M_{n+1}(Q)}_\infty$ in the statement. Finally, $\delta(Q)\leq 2\norm{Q-\ol H Q}_\infty$, so the noise is bounded by $1+2D+4D\norm{Q-\ol H Q}_\infty$. Squaring and applying Cauchy--Schwarz gives the factor $(1+2D)^2+16D^2$. Taking the conditional expectation proves the claim.
\end{proof}

\subsection{Proof of Theorem~\ref{thm:rvi_policy_lower}}\label{subsec:rvi_policy_lower_proof}

\begin{proof}
Write $t_k=\sum_{j=1}^k\alpha_j$, with $t_0=\tau_0=0$, and set
\[
    L=2\ceil{8\sqrt{1+\tau_n}}, \qquad \eps=\frac{1}{16L}.
\]
The states are the integers modulo $L$ and one additional state $x$. Each action is labeled by its destination, so $D=1$ and $|\cA|=|\cS|=L+1$. On the real line define the $L$-periodic function
\[
    h(z)=-\frac{1}{4L}\min_{\ell\in\bZ}|z-t_n-\ell L|.
\]
It takes values in $[-1/8,0]$ and is $4\eps$-Lipschitz. Set $h(x)=h(0)$. On the cycle, the action that advances from $i$ to $i+1$ earns $1/2+h(i)-h(i+1)$. At $x$, entering the cycle leads to state $1$ and earns the same reward as advancing from $0$. Staying at $x$ earns $1/2-\eps$. Every other action earns zero. The advance, enter, stay, and zero-reward Q-values are the entries of $\bar Q_k$ at these four kinds of state-action pairs.

All rewards lie in $[0,1]$. On every edge $s\to s'$ the reward plus $h(s')-h(s)$ is at most $1/2$, with equality on the advance and enter actions. Telescoping along a trajectory bounds its average reward by $1/2$, and the policy that enters and then advances attains this value from every state. Thus $J\ust=1/2$. Taking $Q\ust(s,a)=r(s,a,s')-1/2+h(s')$ gives $V_{Q\ust}(s)=h(s)$ at every state, so \eqref{eq:rvi_aroe} holds and $\norm{Q\ust}_\infty\leq 1$.

By the proof of Lemma~\ref{lem:equiv_iter}, $Q_k$ and $\bar Q_k$ have the same greedy actions for every $f$. To compute the advance Q-values of $\bar Q_k$, let $N_k$ be the sum of independent Bernoulli variables with means $\alpha_1,\ldots,\alpha_k$, and let $N_0=0$. The averaging in the update gives
\begin{equation}\label{eq:cycle_advance_value}
    \bar Q_k(i,i+1)=h(i)-\bE h(i+N_k)=V_{\bar Q_k}(i).
\end{equation}
Here the expectation represents the deterministic averaging. To verify the identity, induct on $k$, keeping also $V_{\bar Q_k}(x)\leq 1/8$. At $k=0$ both claims hold. At step $k$, every zero-reward target in \eqref{rvi_km_iter} is at most $-1/2+1/8$, while every advance target is at least $-1/8-1/8$. The enter action has the same target and initial Q-value as the advance action at $0$. Convex averaging therefore preserves strict dominance over the zero-reward actions from the first step. Substituting the identity at $k-1$ into the advance update gives \eqref{eq:cycle_advance_value} by conditioning on the last Bernoulli variable. The enter Q-value is consequently at most $1/8$, and so is the updated stay Q-value since its target is $V_{\bar Q_{k-1}}(x)-\eps$.

The enter Q-value also dominates the zero-reward Q-values at $x$, so $V_{\bar Q_k}(x)=\max\{\bar{Q}_k(x,x),\bar{Q}_k(x,1)\}$. Couple $N_k$ and $N_{k-1}$ using the same first $k-1$ variables. Since $\bar{Q}_k(x,1)=h(0)-\bE h(N_k)$, the Lipschitz bound gives $|\bar{Q}_k(x,1)-\bar{Q}_{k-1}(x,1)|\leq 4\eps\alpha_k$. The stay update is
\[
    \bar{Q}_k(x,x)=(1-\alpha_k)\bar{Q}_{k-1}(x,x)+\alpha_k\bigl(\max\{\bar{Q}_{k-1}(x,x),\bar{Q}_{k-1}(x,1)\}-\eps\bigr).
\]
In particular, $\bar{Q}_k(x,x)\geq \bar{Q}_{k-1}(x,x)-\eps\alpha_k$. Also $\bar{Q}_k(x,x)\geq \bar{Q}_k(x,1)-5\eps$ for all $k$. Indeed, this holds at zero, and the stay update under this induction hypothesis gives
$\bar{Q}_k(x,x)\geq \bar{Q}_{k-1}(x,1)-5\eps+4\eps\alpha_k\geq \bar{Q}_k(x,1)-5\eps$.

It remains to compare the enter Q-value at two times half a turn apart. Choose the largest $m$ with $t_n-t_m\geq L/2$. Such an $m$ exists since $t_n\geq100$ and $L/2\leq 8\sqrt{1+\tau_n}+1\leq 8\sqrt{1+t_n}+1\leq t_n$, using $\tau_n\leq t_n$. Since $\alpha_{m+1}\leq1$, we have $L/2\leq t_n-t_m<L/2+1$. Thus $h(t_n)=0$ and $h(t_m)\leq-4\eps(L/2-1)$. Moreover, $\bE N_k=t_k$ and $\operatorname{Var}(N_k)=\tau_k$, so
\[
    |\bE h(N_k)-h(t_k)|\leq 4\eps\,\bE|N_k-t_k|\leq 4\eps\sqrt{\tau_k}.
\]
It follows that $\bar{Q}_m(x,1)-\bar{Q}_n(x,1)\geq4\eps(L/2-1-2\sqrt{\tau_n})$. Using the two bounds on the stay Q-value and $16\sqrt{\tau_n}\leq L$ yields
\begin{align*}
    \bar{Q}_n(x,x)-\bar{Q}_n(x,1)
    &\geq \bar{Q}_m(x,1)-\bar{Q}_n(x,1)-\eps(5+t_n-t_m)\\
    &\geq \eps\bigl(4(L/2-1-2\sqrt{\tau_n})-5-L/2-1\bigr)
     \geq \eps(L-10)>0 .
\end{align*}
Every greedy policy therefore stays at $x$ and earns $1/2-\eps$ there, while advancing on the cycle earns $1/2$. The policy suboptimality is exactly $\eps=1/(16L)$. Since $L\leq18\sqrt{1+\tau_n}$ and $|\cS|=|\cA|=L+1$, this proves the theorem.
\end{proof}

The constructed MDP has deterministic transitions, so $M_{k+1}(\bar Q_k)=0$ at every step. Proposition~\ref{prop:samplepath_bdd} uses no property of the stepsizes beyond $0<\alpha_k\leq1$, so it gives $\|\bar Q_n-\bar H\bar Q_n\|_\infty\leq 2\|Q_0-Q\ust\|_\infty\varphi(\tau_n)$. By~\eqref{eq:policy_residual_transfer} and $4\varphi(t)\leq 5/\sqrt{1+t}$ for $t\geq0$, we get $\Delta_n\leq 5\|Q_0-Q\ust\|_\infty/\sqrt{1+\tau_n}$. Hence, on the constructed instance, the lower bound of Theorem~\ref{thm:rvi_policy_lower} is of the right order.

\section{Auxiliary Results}
\label{sec:aux}

Throughout this appendix, the stepsizes satisfy Assumption~\ref{assum:stepsize}, and $\beta_n(a)$ is as defined in~\eqref{def:beta}.

\begin{lemma}\label{lem:phi_bdd}
    For $0\le k<n$,
    \begin{align}
        \varphi(\tau_n-\tau_k)
        &\le \min\flbr{1,\frac{2}{\sqrt{\pi}}\frac{(n+K_0)^{a/2}}{\sqrt{n-k}}}.
        \label{eq:phi_sharp}
    \end{align}
    In particular, for $0\le k\le n/2$ and $n\ge1$,
    \begin{align}
        \varphi(\tau_n-\tau_k)
        &\le \frac{4}{\sqrt{\pi}}\left(\frac{K_0}{n+K_0}\right)^{(1-a)/2}.
        \label{eq:phi_beta}
    \end{align}
    The sum of the kernel satisfies
    \begin{align}
        \sum_{k=1}^n\varphi(\tau_n-\tau_k)
        &\le 1+\frac{4}{\sqrt{\pi}}(n+K_0)^{a/2}\sqrt n.
        \label{eq:phi_sum}
    \end{align}
\end{lemma}

\begin{proof}
    For $1\le j\le n$, we have $\alpha_j\ge(n+K_0)^{-a}$ and $1-\alpha_j\ge1-2^{-1/2}>1/4$. Thus
    \begin{align*}
        \tau_n-\tau_k=\sum_{j=k+1}^n\alpha_j(1-\alpha_j) \geq \tfrac14(n-k)(n+K_0)^{-a},
    \end{align*}
    which gives~\eqref{eq:phi_sharp}. If $n\ge K_0$ and $k\le n/2$, then $n-k\ge(n+K_0)/4$, so \eqref{eq:phi_sharp} gives $\varphi(\tau_n-\tau_k)\le(4/\sqrt{\pi})(n+K_0)^{-(1-a)/2}$.
    If $n<K_0$, the right-hand side of~\eqref{eq:phi_beta} exceeds one. This proves~\eqref{eq:phi_beta} in both cases. Finally, sum~\eqref{eq:phi_sharp} using $\sum_{h=1}^{n-1}h^{-1/2}\le2\sqrt n$ and add $\varphi(0)=1$, which proves \eqref{eq:phi_sum}.
\end{proof}

\begin{lemma}\label{lem:useful_bdd}
    For $b>1$ and $n\ge1$,
    \[
        \sum_{k=1}^n (k+K_0)^{-b}\prod_{j=k+1}^n(1-\alpha_j)^2
        \le C(n+K_0)^{-(b-a)},
    \]
    where $C$ depends only on $a$ and $b$.
\end{lemma}

\begin{proof}
    Since $1-x\le e^{-x}$ and $\alpha_j\ge(n+K_0)^{-a}$ for $j\le n$, the product is at most $\exp(-2(n-k)(n+K_0)^{-a})$. Partition the set of indices into two sets. 
    
    On the first, $n-k > (n+K_0)/2$. There, the product is bounded as $\exp(-2(n-k)(n+K_0)^{-a}) < \exp(-(n+K_0)^{1-a})$. Let $r\coloneqq(b-a)/(1-a)$. Since $e^{-x}\leq (r/e)^r x^{-r}$ for $x>0$, the product is at most $(r/e)^r(n+K_0)^{-(b-a)}$. Since $\sum_{k\geq1}(k+K_0)^{-b}\leq \sum_{k\geq1}k^{-b}\leq b/(b-1)$, the sum over these indices is at most $C(n+K_0)^{-(b-a)}$.
    
    On the other set where $n-k\le(n+K_0)/2$, we have $(k+K_0)^{-b} \leq 2^b(n+K_0)^{-b}$. Summing the exponential over $n-k\ge0$ gives a geometric series bounded by $C(n+K_0)^a$. This contribution is also at most $C(n+K_0)^{-(b-a)}$. This concludes the proof.
\end{proof}

\begin{corollary}\label{cor:bdd_p_q}
    For every $n\ge1$,
    \[
        \left(\sum_{k=1}^n(\rho\uc{n}_k)^2\right)^{1/2}\le Cp_n,\qquad
        \left(\sum_{k=1}^n(\rho\uc{n}_k)^2(k+K_0)^{-(1-a)}\right)^{1/2}\le Cq_n,
    \]
    where $C$ depends only on $a$.
\end{corollary}

\begin{proof}
    Apply Lemma~\ref{lem:useful_bdd} with $b=2a$ and $b=1+a$, respectively, and take square roots.
\end{proof}

\begin{lemma}\label{lem:bdd_An}
    Let $A_n$ be as in~\eqref{def:An}. For every $n\ge1$,
    \begin{align*}
        A_n\le C
        \begin{cases}
            (n+K_0)^{1/2-a}, & \tfrac12<a<\tfrac23,\\[1mm]
            (n+K_0)^{-1/6}\bigl(1+\log(1+n/K_0)\bigr), & a=\tfrac23,\\[1mm]
            K_0^{1-3a/2}(n+K_0)^{-(1-a)/2}, & \tfrac23<a<1,
        \end{cases}
    \end{align*}
    where $C$ depends only on $a$. Consequently, $A_n\le C\beta_n(a)$ and $A_n\le C K_0^{1/2-a}$.
\end{lemma}

\begin{proof}
    Since $\tau_n-\tau_k\le\tau_n$ and $\varphi$ is nonincreasing, the first sum in~\eqref{def:An} is bounded by half of the second. Thus
    \[
        A_n\le 2p_n+
        3\sum_{k=1}^n\alpha_kp_{k-1}\varphi(\tau_n-\tau_k).
    \]
    $p_n=(n+K_0)^{-a/2}\le(n+K_0)^{1/2-a}$ because $a<1$. In the sum we use
    \[
        \alpha_k p_{k-1}
        =(k+K_0)^{-a}(k-1+K_0)^{-a/2}
        \le 2^{a/2}(k+K_0)^{-3a/2}.
    \]

    For $k>n/2$, we have $k+K_0\ge(n+K_0)/2$. Bounding the weights by their maximum on these indices and summing the kernel by~\eqref{eq:phi_sum} gives
    \[
        \sum_{n/2<k\le n}\alpha_kp_{k-1}\varphi(\tau_n-\tau_k)
        \le C(n+K_0)^{-3a/2}\bigl(1+(n+K_0)^{a/2}\sqrt n\bigr)
        \le C(n+K_0)^{1/2-a}.
    \]
    If $n<K_0$, then $k+K_0\ge K_0>(n+K_0)/2$ for every $k$, so the same bound covers the entire sum.

    It remains to consider $n\ge K_0$ and $k\le n/2$. Here $n-k\ge n/2\ge(n+K_0)/4$, so~\eqref{eq:phi_sharp} gives
    $\varphi(\tau_n-\tau_k)\le(4/\sqrt\pi)(n+K_0)^{-(1-a)/2}$.
    Bounding the kernel first and then summing the decreasing weights gives
    \[
        \sum_{1\le k\le n/2}\alpha_kp_{k-1}\varphi(\tau_n-\tau_k)
        \le C(n+K_0)^{-(1-a)/2}\int_0^n(x+K_0)^{-3a/2}\,dx .
    \]
    For $a<2/3$, the integral is at most $C(n+K_0)^{1-3a/2}$, so the product is at most $C(n+K_0)^{1/2-a}$.
    For $a=2/3$, the integral equals $\log(1+n/K_0)$, and the kernel contributes $(n+K_0)^{-1/6}$.
    For $a>2/3$, integrating to infinity bounds the integral by $K_0^{1-3a/2}/(3a/2-1)$.

    Adding the endpoint and the previously bounded indices now gives the displayed rates. In the critical case these terms supply the $1$ alongside the logarithm. For $a>2/3$ they are absorbed because
    \[
       (n+K_0)^{1/2-a}
       =(n+K_0)^{-(1-a)/2}(n+K_0)^{1-3a/2}
       \le (n+K_0)^{-(1-a)/2}K_0^{1-3a/2}.
    \]
    Comparison with~\eqref{def:beta} gives $A_n\le C\beta_n(a)$, using $K_0\ge1$ and $\log(1+n/K_0)\le\log(2n)$.
    For the uniform bound, replacing $n+K_0$ by $K_0$ in the negative powers gives $C K_0^{1/2-a}$ when $a\ne2/3$. At $a=2/3$, factor out $K_0^{-1/6}$ and use $\sup_{u\ge1}u^{-1/6}(1+\log u)<\infty$.
\end{proof}

\begin{lemma}\label{lem:bdd_weighted_convolutions}
    Let $L_n$ and $\ell_0$ be as in Theorem~\ref{thm:hp_residual_as} and let $\widehat A_n$ and $\widehat B_n$ be as in~\eqref{def:Bn_log}. For $n\ge1$,
    \begin{align*}
        \widehat A_n\le C\min\{L_n\beta_n(a),\,\ell_0 K_0^{1/2-a}\},\qquad
        \widehat B_n\le C\ell_0 K_0^{1/2-a}(n+K_0)^{-(1-a)/2},
    \end{align*}
    where $C$ depends only on $a$.
\end{lemma}

\begin{proof}
    Since $L_n$ is nondecreasing, $\widehat A_n\le L_n A_n\le C L_n\beta_n(a)$ by Lemma~\ref{lem:bdd_An}. For the other bounds, first we show 
    \begin{align}
        L_k\le C \ell_0 \left(\frac{k+K_0}{K_0}\right)^{\frac{2a-1}{4}}. \label{lbddsL}
    \end{align}
    \eqref{def:Ln} gives $L_k^2 \leq \ell_0^2 + 2\log\left((k+K_0)/K_0\right)$. Since $a>1/2$ and $(k+K_0)/K_0\ge1$, we have
    \begin{align*}
        \log\left(\frac{k+K_0}{K_0}\right) = \int_1^{\frac{k+K_0}{K_0}}\frac{du}{u} \leq \int_1^{\frac{k+K_0}{K_0}}u^{a-\frac{3}{2}}\,du\ =\frac{2}{2a-1}\left[\left(\frac{k+K_0}{K_0}\right)^{a-\frac{1}{2}}-1 \right].
    \end{align*}
    Using $\ell_0^2\ge1$ and $4/(2a-1) \ge 1$, it follows that $L_k^2 \le \frac{2\ell_0^2}{a-\frac{1}{2}} \left(\frac{k+K_0}{K_0}\right)^{a-\frac{1}{2}}$. Taking square roots yields \eqref{lbddsL}.
    
    Using $k-1+K_0\ge(k+K_0)/2$ and $L_{k-1}\le L_k$, we obtain
    \begin{align}\label{weights}
        \begin{split}
            \alpha_kp_{k-1}L_{k-1} &\le C\ell_0 K_0^{1/2-a}(k+K_0)^{-(1+a)/2} \quad\mbox{and}\\
            \alpha_kq_{k-1}L_{k-1} &\le C\ell_0 K_0^{1/2-a}(k+K_0)^{-1} \left(\frac{K_0}{k+K_0}\right)^{(a-1/2)/2}.
        \end{split}
    \end{align}
    In the definitions of both $\widehat A_n$ and $\widehat B_n$ in~\eqref{def:Bn_log}, the first sum is bounded by the second sum without its factor of two, since $\varphi$ is nonincreasing. It therefore suffices to bound the second and the third terms in both.

    First, consider $n<K_0$, then $k+K_0\ge K_0>(n+K_0)/2$ for every $1\le k\le n$. Using \eqref{eq:phi_sum} and applying the preceding bounds, we obtain
    \begin{align*}
        \sum_{k=1}^{n}\alpha_kp_{k-1}L_{k-1}\varphi(\tau_n-\tau_k) &\le C\ell_0 K_0^{1/2-a}, \quad \mbox{and}\\
        \sum_{k=1}^{n}\alpha_kq_{k-1}L_{k-1}\varphi(\tau_n-\tau_k) &\le C\ell_0 K_0^{1/2-a}(n+K_0)^{-(1-a)/2}.
    \end{align*}
    Consider indices $k>n/2$. Here $k+K_0\ge(n+K_0)/2$. The same bounds for the sums starting at $k>n/2$ hold. It remains to treat $n\ge K_0$ and $k\le n/2$. For these indices, $n-k\ge \frac{n+K_0}{4}$. Also, from~\eqref{eq:phi_sharp}, $\varphi(\tau_n-\tau_k) \le \frac{4}{\sqrt\pi}(n+K_0)^{-(1-a)/2}$. Using some algebraic manipulation, we have
    \begin{align*}
        \sum_{k=1}^{\floor{n/2}}(k+K_0)^{-\frac{1+a}{2}} \le C(n+K_0)^{\frac{1-a}{2}}\quad \mbox{and} ~\sum_{k=1}^{\floor{n/2}}(k+K_0)^{-1} \bigg(\frac{K_0}{k+K_0}\bigg)^{\frac{2a-1}{4}} \le C.
    \end{align*}
    Using \eqref{weights} and multiplying these two sums by the common bound on $\varphi(\tau_n-\tau_k)$ gives,
    \begin{align*}
        \sum_{1\le k\le n/2}\alpha_kp_{k-1}L_{k-1}\varphi(\tau_n-\tau_k)
        &\le C\ell_0 K_0^{1/2-a}, \quad \mbox{and}\\
        \sum_{1\le k\le n/2}\alpha_kq_{k-1}L_{k-1}\varphi(\tau_n-\tau_k)
        &\le C\ell_0 K_0^{1/2-a}(n+K_0)^{-(1-a)/2}.
    \end{align*}
    Finally, using \eqref{lbddsL}, we obtain $ p_nL_n\le C\ell_0 K_0^{1/2-a}$. Further, the desired bound holds on $\widehat B_n$, since $q_nL_n=(n+K_0)^{-(1-a)/2}p_nL_n$. Combining the second and final-term estimates completes the proof.
\end{proof}

\section{Results Related to Martingale Difference Sequences}
\label{sec:mds}
A version of the following result can be found in~\cite{chen2020finite}.
\begin{lemma}\label{lem:finite_dim_martingale_ineq}
    There exists a constant $C_d>0$, depending only on $\norm{\cdot}$ and $d$, such that, for every finite $\bR^d$-valued martingale difference sequence $\{\delta_k\}_{k=1}^{n}$ with respect to filtration $\{\cF_k\}_{k\geq0}$,
    \begin{align*}
        \bE\norm{\sum_{k=1}^{n}{\delta_k}}^2 \leq C_d \sum_{k=1}^{n}{\bE\norm{\delta_k}^2}.
    \end{align*}
    In particular, if $\norm{\cdot}=\norm{\cdot}_p$, $p \in [2,\infty]$, then $C_d = \inf_{2\leq m\leq p}{(m-1)\, d^{\frac{2}{m} - \frac{2}{p}}}$.
\end{lemma}
\begin{proof}
    Since all norms on $\bR^d$ are equivalent, there exist constants $c_1,c_2>0$ such that for all $x \in \bR^d$, $\norm{x} \leq c_1\norm{x}_2$ and $\norm{x}_2 \leq c_2\norm{x}$. Therefore, using the orthogonality of Euclidean martingale differences,
    \begin{align*}
        \bE\norm{\sum_{k=1}^{n}{\delta_k}}^2 \leq c_1^2 \bE\norm{\sum_{k=1}^{n}{\delta_k}}_2^2 = c_1^2 \sum_{k=1}^{n}{\bE\norm{\delta_k}_2^2} \leq c_1^2 c_2^2 \sum_{k=1}^{n}{\bE\norm{\delta_k}^2}.
    \end{align*}
    The first claim follows by taking $C_d=c_1^2c_2^2$.

    Let $g(x) \coloneqq \tfrac{1}{2}\norm{x}_m^2$, which is convex and $(m-1)$-smooth with respect to $\norm{\cdot}_m$ for $m \ge 2$ \cite{beck2017first}. From the Descent Lemma~\cite{nesterov2013introductory} for smooth functions,
    \begin{align*}
        g(y) \le g(x) + \langle \nabla g(x), y - x \rangle + \frac{m-1}{2} \norm{x-y}_m^2, \qquad \forall\, x,y \in \mathbb{R}^d.
    \end{align*}
    Define $S_0 \coloneqq 0$ and $S_k \coloneqq S_{k-1} + \delta_k$ for $k \ge 1$. Applying smoothness at $x = S_{k-1}$, $y = S_k$,
    \begin{align*}
        g(S_k) \leq g(S_{k-1}) + \langle \nabla g(S_{k-1}), \delta_k \rangle + \frac{m-1}{2} \norm{\delta_k}_m^2.
    \end{align*}
    Taking $\bE[\cdot \mid \cF_{k-1}]$: since $S_{k-1}$ is $\cF_{k-1}$-measurable and $\bE[\delta_k \mid \cF_{k-1}] = 0$, the linear term vanishes, leaving
    \begin{align*}
        \bE[g(S_k) \mid \cF_{k-1}] \le g(S_{k-1}) + \frac{m-1}{2} \bE\sqbr{\norm{\delta_k}_m^2 \mid \cF_{k-1}}.
    \end{align*}
    Taking total expectation and telescoping from $k=1$ to $n$, using $g(S_0) = 0$,
    \begin{align}
        \bE[\norm{S_n}_m^2] \le (m-1) \sum_{k=1}^n \bE\sqbr{\norm{\delta_k}_m^2}. \label{S_n_delta_bdd}
    \end{align}
    Finally, we convert $\norm{\cdot}_m$ to $\norm{\cdot}_p$ on both sides.~Since $m \leq p$, for all $x \in \bR^d$,
    \begin{align*}
        \norm{x}_p \leq \norm{x}_m \leq d^{\frac{1}{m} - \frac{1}{p}}\norm{x}_p.
    \end{align*}
    Combining the above bound with \eqref{S_n_delta_bdd}, we prove the lemma.
\end{proof}

\begin{corollary}\label{cor:15prime-logd}
    For $d \geq 1$, $p\in[2,\infty]$, and every martingale difference sequence as in Lemma~\ref{lem:finite_dim_martingale_ineq},
    \begin{align*}
        \bE\sqbr{\norm{\sum_{k=1}^n \delta_k}_p^2} \leq 2e \log(2d) \sum_{k=1}^n \bE\sqbr{\norm{\delta_k}_p^2}.
    \end{align*}
\end{corollary}
\begin{proof}
    We bound the constant of Lemma~\ref{lem:finite_dim_martingale_ineq}. If $d\leq2$, take $m=2$: $d^{1-2/p}\leq 2\leq 2e\log(2d)$. If $d\geq3$ and $p\leq2\log(d)$, take $m=p$: $p-1\leq 2\log(d)$. If $d\geq3$ and $p>2\log(d)$, take $m=2\log(d)\in[2,p)$: $(m-1)d^{2/m-2/p}\leq 2\log(d)\,d^{1/\log(d)}=2e\log(d)$. In all cases, the constant is at most $2e\log(2d)$.
\end{proof}

\begin{lemma}[Azuma-Hoeffding inequality~{\cite[Corollary~2.20]{wainwright2019high}}]\label{lem:ah_ineq}
    Let $\{X_i\}$ be a $\bR$-valued martingale difference sequence with respect to a filtration $\{\cF_i\}$ and $|X_i| \leq c_i,~\forall i$. Then for all $\eps > 0$ and $n \in \{1,2,\ldots\}$,
    \begin{align*}
        \bP\br{\sum_{i = 1}^{n}{X_i} \geq \eps } \leq e^{-\frac{\eps^2}{2\sum_{i = 1}^{n}{c_i^2}}}.
    \end{align*}
\end{lemma}

\bibliographystyle{siamplain}
\bibliography{refs}

\end{document}